\documentclass[10pt,twocolumn,letterpaper]{article}

\usepackage[pagenumbers]{cvpr} 

\definecolor{cvprblue}{rgb}{0.21,0.49,0.74}
\usepackage[pagebackref,breaklinks,colorlinks,allcolors=cvprblue]{hyperref}
\usepackage{url}

\usepackage{graphicx}
\usepackage{amsmath}
\usepackage{amssymb}
\usepackage{booktabs}
\usepackage{enumitem}
\usepackage{multirow}
\usepackage{wrapfig}
\usepackage{makecell}
\usepackage[accsupp]{axessibility}
\usepackage{footnote}
\usepackage{comment}

\usepackage{algorithm}
\usepackage[noend]{algcompatible}
\usepackage[
  separate-uncertainty = true,
  multi-part-units = repeat
]{siunitx}

\usepackage[capitalize]{cleveref}
\crefname{section}{Sec.}{Secs.}
\Crefname{section}{Section}{Sections}
\Crefname{table}{Table}{Tables}
\crefname{table}{Tab.}{Tabs.}

\newcommand{\nickname}{ScaleMore}

\title{\nickname{}: Scaling Object Motion Representations for Robotic Manipulation}

\author{\normalsize 
Shouwang Huang\textsuperscript{1}, 
Zihui Zhang\textsuperscript{1}, 
Jinxi Li\textsuperscript{1}, 
Hao Li\textsuperscript{1}, 
Yafei Yang\textsuperscript{1}, 
Peng Yun\textsuperscript{1}, 
Jianan Wang\textsuperscript{2}, 
Bo Yang\textsuperscript{1} \\
\normalsize \textsuperscript{1}vLAR Group, The Hong Kong Polytechnic University \quad \textsuperscript{2}Astribot \\
{\tt\small \url{https://vlar-group.github.io/ScaleMore.html}}
}

\begin{document}
\captionsetup{hypcap=false}
\twocolumn[{%
\renewcommand\twocolumn[1][]{#1}%
    \maketitle
    \begin{center}
        \vspace{-21pt}
        \centering
        \includegraphics[width=0.94\linewidth]{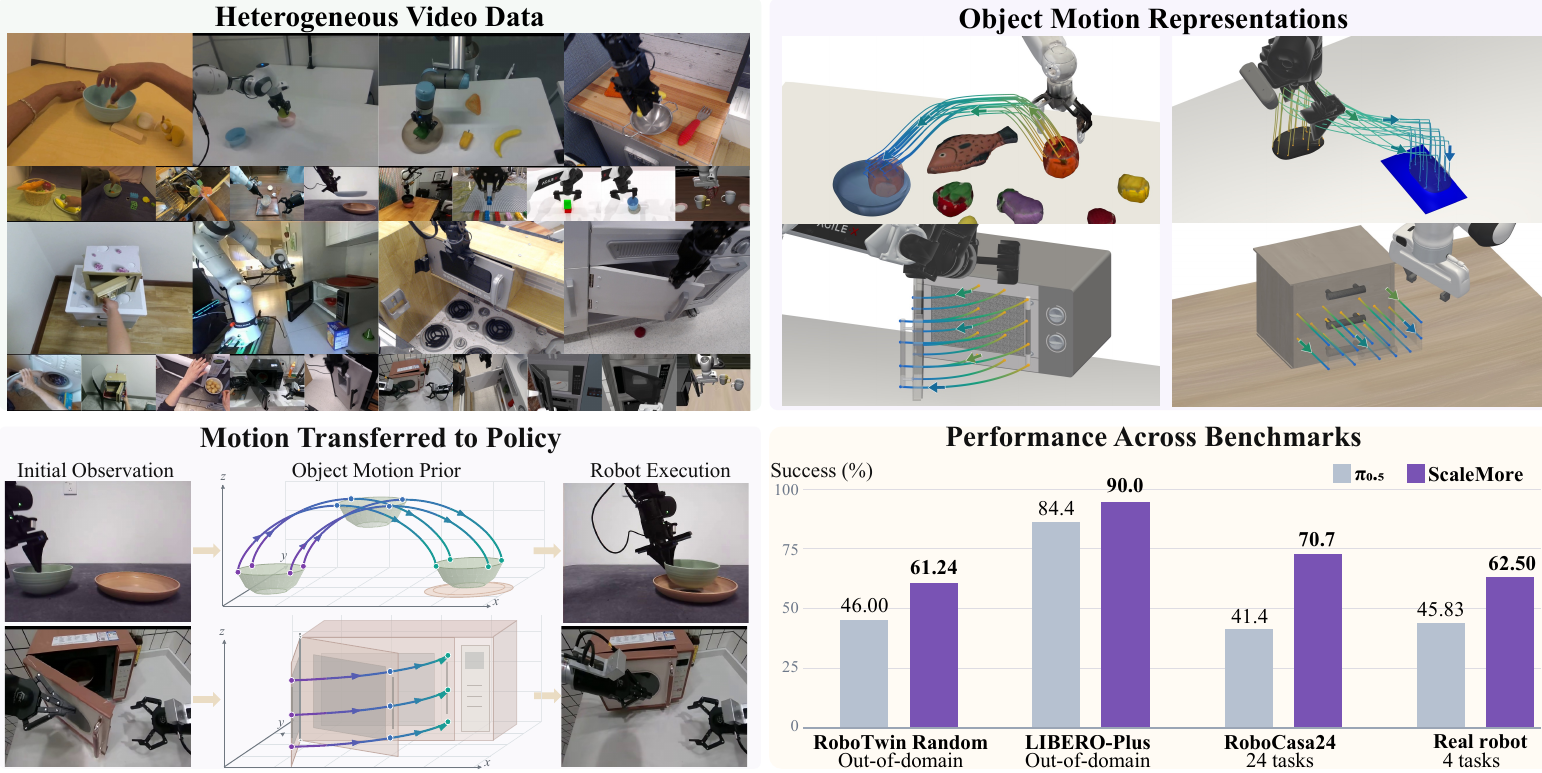}
        \vspace{-10pt}
        \captionof{figure}{We present \textbf{\nickname{}}, which learns latent object motion representations from heterogeneous video data. These learned motion priors are then transferred to downstream action policy learning, achieving state-of-the-art success rates across multiple benchmarks.}
        \label{fig:opening}
        \vspace{-5pt}
    \end{center}
}]

\begin{abstract}
\addvspace{-10pt}%
World action models often struggle with synthesizing redundant pixels rather than modeling object physical dynamics. To address this, we introduce \textbf{\nickname{}}, a new framework that shifts the focus from pixel generation to spatiotemporal, object-centric motion generation. Our approach comprises three key components: 1) an embodiment-agnostic spatiotemporal motion representation extracting object dynamics from 3D foundation models without cross-embodiment alignment; 2) a large-scale motion pretraining paradigm on unannotated, multi-source videos that exhibits predictable empirical scaling laws; and 3) a joint motion-action post-training integrating motion priors into downstream robot policies via bidirectional attention. By enabling anticipated object dynamics to guide action generation, \nickname{} significantly improves physical reasoning and control. Extensive experiments across diverse simulated and real-world manipulation benchmarks demonstrate that grounding robot policies in scalable object motion representations yields superior generalization and execution performance.
\end{abstract}
 \vspace{-22pt}    

\section{Introduction}

World action models (WAMs)~\cite{World2026,Causal2026,FastWAM2026} have emerged as a promising paradigm for embodied intelligence by jointly forecasting visual observations and robot controls, enabling agents to anticipate environmental changes before acting.
However, synthesizing video frames diverts substantial capacity to redundant appearance and geometry.
Central to world modeling is motion dynamics, bridging scene understanding and physical interaction by capturing how objects evolve under manipulation rather than how pixels look.

Building on this insight, recent studies~\cite{General2025,Objectcentric2025,3DFlowAction2025,SPOT2025,ObjectForesight2026,M02026,PointWorld2026} have explored motion-centric world models that shift focus from modeling pixels to physical dynamics. They typically describe motion in 3D object space via point trajectories~\cite{zhang2026molmomotion,M02026}, 2D/3D flow~\cite{3DFlowAction2025}, or 6D poses~\cite{SPOT2025,ObjectForesight2026}, demonstrating promising progress toward scalable motion learning. However, because physical motion is fundamentally a 3D spatiotemporal evolution, grounding it in spatiotemporal latent spaces derived from foundation models \cite{VGGT2025,Deja2026} offers a more effective representation than in explicit 3D coordinates. Therefore, we ask:

\textit{How can we construct such a spatiotemporal latent representation for object-centric motion, and can it be scaled up to benefit downstream embodied intelligence?}

To answer this question, we propose \textbf{\nickname{}}, a new framework that learns scalable object-centric motion across heterogeneous embodied manipulation video data and empowers robot policies. Our framework comprises three essential components: 1) \textbf{a spatiotemporal motion representation}, which represents 3D object dynamics by a smooth, embodiment-agnostic latent code without cross-embodiment alignment; 2) \textbf{large-scale motion pretraining}, which leverages this representation to acquire transferable motion priors from raw video data without action labels; and 3) \textbf{joint motion–action post-training}, which transfers motion priors to downstream robot policies.

The core of our framework is the spatiotemporal object motion representation, built upon two key principles: 1) \textit{object-centric formulation}: since physical manipulation is governed by the state transitions of target objects rather than the morphology of a manipulator, isolating target object dynamics naturally unifies human demonstrations, real-world robot trajectories, and simulation rollouts; and 2) \textit{correspondence-grounded motion latents}: because motion is fundamentally defined by how objects evolve across 3D space over time, encoding object dynamics within the feature space of 3D foundation models~\cite{VGGT2025,Deja2026} captures rich spatiotemporal correspondences. To instantiate this latent representation, we train a \textbf{motion tokenizer} that interacts with dense spatiotemporal features from foundation backbones using object-anchored queries, supervised through the reconstruction of explicit point trajectories~\cite{zhang2026tapip3d}.

\begin{figure}[t]
\setlength{\abovecaptionskip}{ 2 pt}
\centering
\centerline{\includegraphics[width=0.9\linewidth]{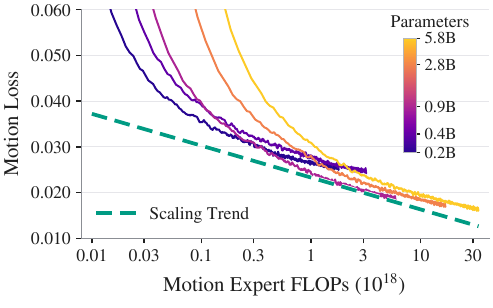}}
\caption{Motion loss across compute budgets for each model size, showing a log-linear decline with an empirical scaling law.}
\label{fig:scaling}\vspace{-0.4cm}
\end{figure}

For large-scale motion pretraining, we freeze this motion tokenizer and train a \textbf{motion expert} to predict future motion embeddings conditioned on initial visual observations and language instructions. Since neither the tokenizer nor the conditioning context requires action labels or kinematic calibration, we can jointly train on diverse manipulation videos under a unified flow-matching objective. As shown in Figure~\ref{fig:scaling} and detailed in Section \ref{sec:analysis}, generation performance scales predictably with training compute, exhibiting a clear empirical scaling law and confirming that object-centric motion generation is effectively scalable within this spatiotemporal latent space.

Lastly, to translate these learned motion priors into effective robot control, we pair our pretrained motion expert with a pretrained policy model, \eg{}, $\pi_{0.5}$~\cite{P052025}, for \textbf{joint motion-action post-training}. Through bidirectional attention, predictive object motion embeddings continuously guide action generation, enabling the policy to reason about how objects should move. By transferring \textbf{scale}d \textbf{mo}tion \textbf{re}presentations to downstream robot control, \textbf{\nickname{}} achieves substantial gains across simulated and real-world manipulation benchmarks. Our key contributions are:
\begin{itemize}[leftmargin=*]
\setlength{\itemsep}{1pt}
\setlength{\parsep}{1pt}
\setlength{\parskip}{1pt}
    \item We introduce a spatiotemporal motion representation that unifies heterogeneous video data across diverse embodiments, free from explicit cross-embodiment alignment. 
    \item We develop an action-free large-scale motion pretraining paradigm and systematically investigate its scaling behavior, revealing an empirical scaling trend.
    \item We integrate pretrained motion priors into downstream robot policies through motion–action post-training, demonstrating superior manipulation performance and generalization across multiple benchmarks.
\end{itemize}

\section{Related Works}
\begin{figure*}[t]
\centering
\includegraphics[width=1.0\linewidth]{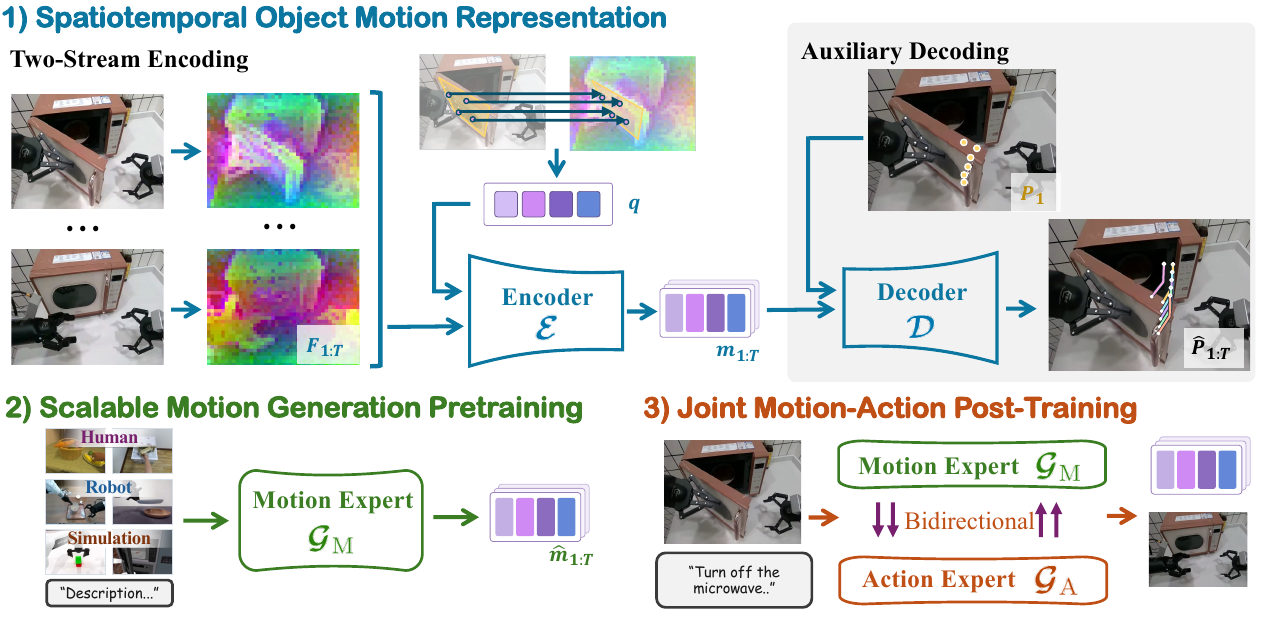}
\vskip -0.1in
\caption{Our framework comprises three components. \textbf{Top}: Learning spatiotemporal object motion representation from heterogeneous video data via a two-stream encoding and auxiliary decoding architecture. \textbf{Bottom-left}: Large-scale pretraining for motion generation using diverse video data. \textbf{Bottom-right}: Joint motion-action post-training to guide robot manipulation.}
\label{fig:framewrok}
\vspace{-0.45cm}
\end{figure*}

\phantom{xw}\textbf{VLAs and WAMs:}
Building on advances in large language models (LLMs)~\cite{GPT42023,Qwen252024} and vision-language models (VLMs)~\cite{LLaVA2023,Qwen25VL2025}, vision-language-action (VLA) models~\cite{RT22023,OpenVLA2025,P02025,P052025,XVLA2026} unify visual perception, language understanding, and action generation within an end-to-end framework. While this paradigm transfers rich semantic reasoning to robot control, relying solely on action supervision fails to explicitly model how the physical world evolves during interaction, limiting generalization to novel manipulation dynamics.
World Action Models (WAMs) offer a complementary approach by modeling future state to support robot control. Early efforts generate video frames or image subgoals as intermediate plans~\cite{Learning2023,ZeroShot2024,AVDC2023} or jointly predict future observation and robot actions~\cite{Unleashing2024,GR22024,Seer2024}. Empowered by large-scale video generation, recent world action models leverage pretrained video backbones to capture visual dynamics alongside action generation~\cite{Causal2026,Motus2026,Cosmos2026,World2026,FastWAM2026}. To bypass costly pixel synthesis, alternative methods predict compact future visual features~\cite{FLARE2025,MiniWAM2026,LaWAM2026}. Unlike dense visual prediction methods that entangle appearance and embodiment morphology, our work targets object-centric 3D dynamics to provide unified priors into policy models.

\textbf{Motion-Centric World Models:}
Motion-centric world models make physical changes an explicit prediction target through geometric descriptions of object and scene motion. Image-space methods predict 2D point trajectories or optical flow~\cite{Anypoint2024,Track2Act2024,Flow2025}, yet 2D projections alone cannot uniquely resolve 3D spatial interactions. Consequently, recent works model motion directly in 3D via object-centric 3D flow~\cite{General2025,Objectcentric2025,3DFlowAction2025,ObjectWorld2026}, 3D point trajectories~\cite{TraceGen2026,M02026,zhang2026molmomotion,PointWorld2026,PointZero2026,TraceWAM2026}, or 6D object pose trajectories~\cite{SPOT2025,ObjectForesight2026,EgoFlow2026}, providing explicit geometric guidance for planning and control~\cite{General2025,SPOT2025,Dream2Flow2026}. Moreover, motion supervision can be derived from videos without requiring embodiment-specific robot action annotations, facilitating learning from heterogeneous human and robot manipulation data~\cite{General2025,Objectcentric2025,3DFlowAction2025,TraceGen2026,M02026,zhang2026molmomotion,ObjectForesight2026,MotionForesight2026}. However, directly generating explicit 3D coordinates or trajectories remains sensitive to rapid geometric variations, kinematic shifts and tracking noise. Thus our model encodes 3D object motion into a smooth latent space, unlocking stable large-scale generative pretraining. \vspace{-0.1cm}

\textbf{Latent Motion and Action Learning:} Learning latent motion from videos provides compact prediction targets for acquiring manipulation knowledge without robot action annotations. Early approaches directly encode changes between video frames into discrete latent tokens, bridging visual transitions and robot action learning~\cite{Latent2025,Moto2025}. Subsequent work explores task-aware learning to capture task-relevant dynamics~\cite{UniVLA2025,ConLA2026,Predictive2026} and continuous representations to preserve fine-grained motion information~\cite{CoMo2026,LaWM2026,CLAM2026}. Geometry-aware approaches further ground latent representations in physical motion through supervision on temporal 3D geometric changes~\cite{GeoMoLa2026,GeoLAM2026,LAWM3D2026}. Beyond representation learning, recent works explore different ways to integrate latent motion into robot action generation. Some approaches learn mappings from latent actions to executable robot commands~\cite{Latent2025,Moto2025,UniVLA2025,CLAM2026}. Others leverage predicted motion features or latent visual subgoals to guide action generation, providing policies with information about anticipated scene changes~\cite{LaMP2026,LaWAM2026,GeomVLA2026}. Recent approaches further explore unified motion–action modeling, jointly predicting motion representations and executable actions~\cite{Unified2026,UNITAS2026,GeoLAM2026,TraceWAM2026}. Distinct from these approaches that encode full-frame transitions or embodiment-specific movements, our framework focuses on manipulated objects to achieve a more general motion representation.

\section{\nickname{}}
Our \nickname{} comprises three learning stages. First, we train a motion tokenizer to convert raw manipulation videos into spatiotemporal and object-centric motion representations (Section~\ref{sec:motion_rep}). Second, with this tokenizer frozen, we scale up a motion expert across multi-source videos to forecast future object motion latents from initial visual and language cues (Section~\ref{sec:pretrain}). Lastly, we jointly post-train the motion expert with an action expert, so they can inform each other and benefit downstream manipulation (Section~\ref{sec:posttrain}).

\subsection{Spatiotemporal Object Motion Representation}
\label{sec:motion_rep}
To facilitate scalable motion learning, our representation must capture rich object spatiotemporal correspondences while remaining embodiment-agnostic, enabling the seamless integration of heterogeneous video data spanning human demonstrations, diverse robot morphologies, and simulation rollouts. We instantiate this representation by training a motion tokenizer based on an encoder-decoder network.

\textbf{Two-Stream Encoding:}
As shown in the top-left panel of Figure~\ref{fig:framewrok}, our motion encoder includes two complementary streams to isolate manipulated object dynamics.

\emph{(1) Spatiotemporal Correspondence Stream:}
Object motion is inherently defined by how corresponding surface points evolve across 3D space over time.
Some studies extract motion from videos by training an encoder~\cite{zhang2026molmomotion} or adopt an existing 2D vision foundation model such as DINO~\cite{simeoni2025dinov3}.
While they can compress visual changes or capture rich semantics, their features lack spatiotemporal consistency, making accurate 3D motion dynamics difficult to capture. Therefore, we leverage a pretrained 3D foundation model~\cite{Deja2026} to reason across multi-frames, producing dense features that preserve coherent 3D spatiotemporal correspondences.
In particular, given a manipulation video clip $\mathcal{V}=\{\boldsymbol{I}_t\}_{t=1}^{T}$ of $T$ frames, we feed the full sequence into this frozen 3D foundation backbone $\boldsymbol{\mathcal{F}}_{\mathrm{geo}}$ to extract temporally aligned spatiotemporal feature maps:
\begin{equation}
\boldsymbol{F} = (\boldsymbol{F}_1, \dots, \boldsymbol{F}_T) = \boldsymbol{\mathcal{F}}_{\mathrm{geo}}(\mathcal{V}),
\label{eq:tracking_features}
\end{equation}
where $\boldsymbol{F}_t\in\mathbb{R}^{H\times W\times C}$ denotes the feature map at frame $t$.
By grounding motion extraction in $\boldsymbol{F}$, the encoder inherits continuous 3D spatiotemporal cues on a smooth feature manifold rather than brittle explicit 3D coordinates.

(2) \emph{Object-Centric Aggregation Stream:}
While the feature sequence $\boldsymbol{F}$ captures spatiotemporal cues, it entangles the motions of background, diverse manipulators (\eg{}, human hands or distinct robot arms), and target objects.
Across heterogeneous data sources, while manipulator morphologies and action spaces vary drastically, the physical evolution of a target object remains smooth and consistent for a given task.
To leverage heterogeneous data sources, we therefore focus on the manipulated objects rather than specific embodiment movements. Accordingly, this stream employs a cross-attention encoder $\boldsymbol{\mathcal{E}}$ to extract object-centric motion from $\boldsymbol{F}$.
Specifically, we randomly sample $K$ points from the manipulated object in the initial frame $\boldsymbol{I}_1$ along with their spatiotemporal features from $\boldsymbol{F}_1$, forming object-centric queries $\boldsymbol{q}\in\mathbb{R}^{K\times C}$.
These queries attend to the full feature sequence $\boldsymbol{F}$ through $\boldsymbol{\mathcal{E}}$, yielding:
\begin{equation}
\boldsymbol{m} = (\boldsymbol{m}_1, \dots, \boldsymbol{m}_T) = \boldsymbol{\mathcal{E}}(\boldsymbol{q},\boldsymbol{F}) \in\mathbb{R}^{T\times K\times C_{\mathrm{m}}},
\label{eq:motion_encoding}
\end{equation}
where $\boldsymbol{m}_t\in\mathbb{R}^{K\times C_{\mathrm{m}}}$ represents the object latent motion representations at frame $t$.
By anchoring queries on the manipulated object, our encoder captures object motion independently of the manipulating embodiment.
Moreover, directly generating explicit 3D trajectories requires modeling rapidly changing point coordinates, posing challenges for motion generation.
In contrast, our latent representation expresses these high-frequency variations as combinations of low-frequency patterns in feature space, thereby improving robustness, as demonstrated in Figure~\ref{fig:robust}.

\textbf{Auxiliary Decoding: }
To ensure that the learned motion latents $\boldsymbol{m}$ preserve 3D physical dynamics, we supervise $\boldsymbol{\mathcal{E}}$ with an auxiliary cross-attention decoder $\boldsymbol{\mathcal{D}}$ trained to reconstruct dense 3D object trajectories.
Since raw manipulation videos lack ground-truth 3D trajectories, we extract pseudo ground-truth using an off-the-shelf 3D point tracker~\cite{zhang2026tapip3d}.
Specifically, for each video clip, we track all $N$ pixels within the initial object mask across all $T$ frames, yielding a dense 3D trajectory sequence $\boldsymbol{p}=(\boldsymbol{p}_1, \dots, \boldsymbol{p}_T)\in\mathbb{R}^{T\times N\times 3}$, where $N \gg K$.
As illustrated in the top-right panel of Figure~\ref{fig:framewrok}, the cross-attention decoder $\boldsymbol{\mathcal{D}}$ takes the initial 3D coordinates of all object points $\boldsymbol{p}_1 \in \mathbb{R}^{N\times 3}$ as queries to attend to the latent motion $\boldsymbol{m}$, reconstructing the dense 3D trajectories:
\begin{equation}
\hat{\boldsymbol{p}} = (\hat{\boldsymbol{p}}_1, \dots, \hat{\boldsymbol{p}}_T) = \boldsymbol{\mathcal{D}}(\boldsymbol{p}_1,\boldsymbol{m}) \in\mathbb{R}^{T\times N\times3}.
\label{eq:trajectory_decoder}
\end{equation}
Crucially, decoupling the $K$ arbitrary point tokens from the $N$ decoding queries forces $\boldsymbol{m}$ to encode a point-agnostic, continuous 3D motion field of the entire object.
We jointly optimize the trainable motion encoder $\boldsymbol{\mathcal{E}}$ and decoder $\boldsymbol{\mathcal{D}}$ using an $\ell_1$ trajectory reconstruction loss:
\begin{equation}
\mathcal{L}_{\mathrm{tok}} = \frac{1}{TN}\sum_{t=1}^{T}\left\|\hat{\boldsymbol{p}}_t - \boldsymbol{p}_t\right\|_1.
\label{eq:rep_loss}
\end{equation}
Once trained, we discard $\boldsymbol{\mathcal{D}}$ and freeze $\boldsymbol{\mathcal{E}}$ to encode motion tokens across heterogeneous video clips.
Further architectural details are provided in Appendix~\ref{app:arch}.

\subsection{Scalable Motion Generation Pretraining}\label{sec:pretrain}
With the well-trained motion encoder $\boldsymbol{\mathcal{E}}$, we can convert large-scale unannotated manipulation videos from diverse sources into unified motion representations, enabling pretraining to learn transferable object dynamics.

\textbf{Conditional Motion Generation: }
We formulate motion pretraining as a conditional generation task, where a motion expert predicts future object-centric motions given the current visual observation and language instruction.
Specifically, for each video clip $\mathcal{V}=\{\boldsymbol{I}_t\}_{t=1}^{T}$, the frozen motion encoder produces
$\boldsymbol{m}=(\boldsymbol{m}_1, \dots, \boldsymbol{m}_T)$ serving as the generation objective, while a pretrained VLM backbone $\boldsymbol{\Phi}$ extracts contextual features
$\boldsymbol{c}$ from the initial observation and language instruction.
Following the conditional flow matching framework, we linearly interpolate between the motion embeddings $\boldsymbol{m}$ and Gaussian noise $\boldsymbol{\epsilon}\sim\mathcal{N}(\mathbf{0},\mathbf{I})$ across a continuous flow timestep $\tau\sim\mathcal{U}(0,1)$:
\begin{equation}
\boldsymbol{m}^{\tau} = (1-\tau)\boldsymbol{m} + \tau\boldsymbol{\epsilon}.
\label{eq:flow_interp}
\end{equation}
As shown in bottom-left panel of Figure \ref{fig:framewrok}, the motion expert $\boldsymbol{\mathcal{G}}_{\mathrm{M}}$ is optimized to predict the velocity field $(\boldsymbol{\epsilon}-\boldsymbol{m})$ conditioned on the context $\boldsymbol{c}$:
\begin{equation}
\mathcal{L}_{\mathrm{pre}} =
\mathbb{E}_{\tau, \boldsymbol{m}, \boldsymbol{\epsilon}} \left\| \boldsymbol{\mathcal{G}}_{\mathrm{M}}(\boldsymbol{m}^{\tau},\tau,\boldsymbol{c}) -
(\boldsymbol{\epsilon}-\boldsymbol{m}) \right\|_2^2.
\label{eq:motion_pretrain}
\end{equation}
After training, future object-centric motion latents $\hat{\boldsymbol{m}}$ are generated by integrating the learned velocity field.

\begin{figure}[t]
\centering
\setlength{\abovecaptionskip}{ 2 pt}
\includegraphics[width=1.0\linewidth]{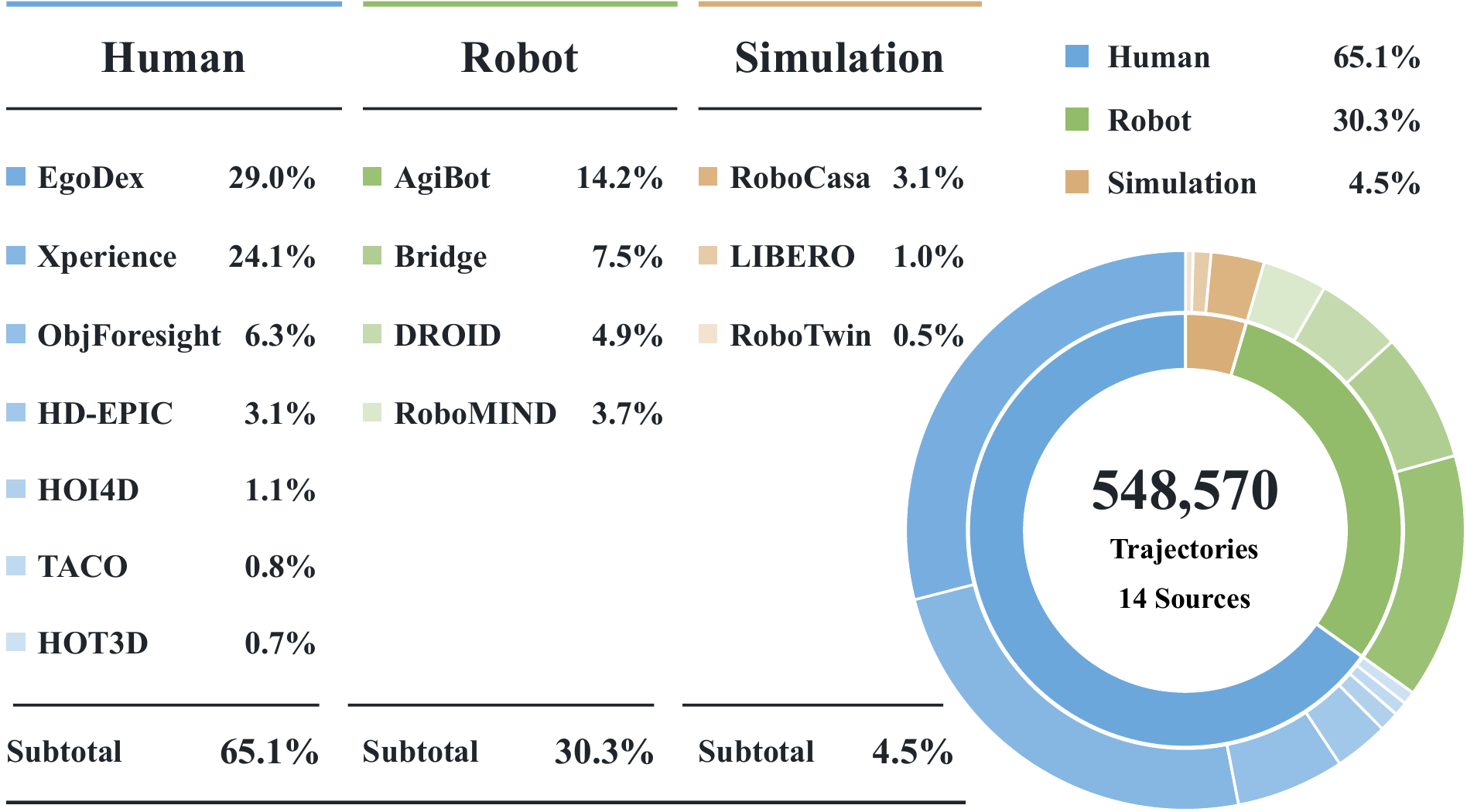}
\caption{Heterogeneous video data for large-scale pretraining.}
\label{fig:data}
\vspace{-0.4cm}
\end{figure}

\textbf{Cross-Domain Pretraining Corpus: }
As both the conditioning context and motion representations are agnostic to manipulator morphology and action spaces, we pretrain $\boldsymbol{\mathcal{G}}_{\mathrm{M}}$ on a curated dataset comprising over $548.6\text{K}$ manipulation trajectories from human demonstrations \cite{EgoDex2026,Xperience10M2026,ObjectForesight2026,HDEPIC2025,HOI4D2022,TACO2024,HOT3D2025}, real-world robots \cite{AgiBot2025,BridgeData2023,RoboMIND2025,DROID2024}, and simulation data \cite{RoboTwin2026,RoboCasa2024,LIBERO2023}, as shown in Figure~\ref{fig:data}.
By systematically scaling both model size and computation, we observe a consistent linear scaling trend, as shown in Figure~\ref{fig:scaling}.
Comprehensive scaling analyses are presented in Section~\ref{sec:analysis}.
The data construction is detailed in Appendix \ref{app:data}. 

\subsection{Joint Motion-Action Post-Training}\label{sec:posttrain}
Large-scale motion pretraining equips $\boldsymbol{\mathcal{G}}_{\mathrm{M}}$ with transferable physical priors of how manipulated objects evolve, naturally complementing the control priors of pretrained robot policies.
To harness both capabilities, as shown in the bottom-right panel of Figure~\ref{fig:framewrok}, we couple our pretrained $\boldsymbol{\mathcal{G}}_{\mathrm{M}}$ with an action expert $\boldsymbol{\mathcal{G}}_{\mathrm{A}}$ initialized from a pretrained VLA model, \eg{}, $\pi_{0.5}$~\cite{P052025}.
Both experts condition on the vision-language context while maintaining separate Transformer parameters to model latent object motion $\boldsymbol{m}$ and robot actions $\boldsymbol{a}$, respectively.
Within each Transformer block, bidirectional attention enables the two experts to exchange information, allowing anticipated object dynamics from $\boldsymbol{\mathcal{G}}_{\mathrm{M}}$ to benefit robot action generation.
The two experts are optimized via a coupled flow-matching objective in the post-training:
\begin{equation}
\mathcal{L}_{\mathrm{post}} = \mathcal{L}_{\mathrm{act}} + \lambda\,\mathcal{L}_{\mathrm{mot}},
\label{eq:posttrain_loss}
\end{equation}
where $\mathcal{L}_{\mathrm{mot}}$ and $\mathcal{L}_{\mathrm{act}}$ are the flow-matching losses on motion and action generation, and $\lambda$ is a balancing weight which is set to 0.1 in our main experiments.

\subsection{Training and Inference Pipeline}\label{sec:pipeline}
\textbf{Training:}
Over the cross-domain data corpus in Figure~\ref{fig:data}, we first train the motion tokenizer ($\boldsymbol{\mathcal{E}}, \boldsymbol{\mathcal{D}}$) via the reconstruction loss $\mathcal{L}_{\mathrm{tok}}$ in Equation~\eqref{eq:rep_loss}, and then discard $\boldsymbol{\mathcal{D}}$ while freezing $\boldsymbol{\mathcal{E}}$.
Second, on the same corpus, we freeze the VLM backbone and pretrain the motion expert $\boldsymbol{\mathcal{G}}_{\mathrm{M}}$ using $\mathcal{L}_{\mathrm{pre}}$ in Equation~\eqref{eq:motion_pretrain}.
Lastly, $\boldsymbol{\Phi}$ and $\boldsymbol{\mathcal{G}}_{\mathrm{M}}$ are coupled with the action expert $\boldsymbol{\mathcal{G}}_{\mathrm{A}}$ and jointly post-trained on downstream action-labeled data via $\mathcal{L}_{\mathrm{post}}$ in Equation~\eqref{eq:posttrain_loss}. More training details are presented in Appendix \ref{app:token} and \ref{app:pretrain}.

\textbf{Inference:}
Conditioned on the VLM context $\boldsymbol{c}$ of the current observation and instruction, $\boldsymbol{\mathcal{G}}_{\mathrm{M}}$ and $\boldsymbol{\mathcal{G}}_{\mathrm{A}}$ synchronously denoise future object motion representations and robot actions, while only the actions are executed.

\section{Experiments}

Starting from the pretrained motion expert, we evaluate \nickname{} via benchmark-specific post-training across three simulation benchmarks, namely \textbf{RoboTwin 2.0}~\cite{RoboTwin2026}, \textbf{LIBERO}~\cite{LIBERO2023}, and \textbf{RoboCasa24}~\cite{RoboCasa2024}, using the average success rate (\textbf{SR}) over all evaluation trials as the primary metric. Beyond simulation, we validate our method on four real-world manipulation deployments. Across these evaluations, we compare our method with published baselines including VLAs~\cite{P02025,P052025,JEPAWAM2026,XVLA2026,ABotM02026,wang2026track4action} and WAMs~\cite{Causal2026,FastWAM2026,M02026,ImageWAM2026,4DWAM2026,LaMP2026,luo2026beingh07,lin2026worldpilot,Cosmos2026}, followed by comprehensive ablation studies and in-depth analyses on the robustness and scaling behavior of our motion representation.

\subsection{Comparisons on Benchmarks}
\label{sec:exp_setup}

\subsubsection{Evaluation on RoboTwin 2.0}
RoboTwin 2.0~\cite{RoboTwin2026} is a challenging benchmark comprising 50 bimanual manipulation tasks. Following the official protocols, we evaluate our model under both in-domain and out-of-domain settings: 
1) \textbf{In-domain:} We post-train the model on 50 demonstrations per task and evaluate it across 100 trials per task under the standard clean environment configuration. 
2) \textbf{Out-of-domain:} By directly deploying the in-domain post-trained policy without further tuning, we evaluate its generalization across 100 trials per task under standard randomized environmental perturbations.

\textbf{Results \& Analysis:} 
Table~\ref{tab:robotwin} presents the quantitative comparisons on RoboTwin 2.0 across the in-domain and out-of-domain settings, along with the average results.

Our method consistently achieves state-of-the-art performance on both evaluation settings, leading to a significant improvement in success rate from 61.65\% to 73.96\% on average. For the in-domain evaluation, \nickname{} reaches 86.68\%, outperforming the best baselines by around 2\%. The advantage is more pronounced in the out-of-domain setting, where \nickname{} achieves 61.24\% compared with 46.00\% for $\pi_{0.5}$ and 41.80\% for 4D-WAM, demonstrating the strong generalization ability of \nickname{} on unseen environments. More results are provided in Appendix \ref{app:robotwin}.

\begin{table}[t]
\centering
\setlength{\abovecaptionskip}{ 2 pt}
\caption{Success rates (\%) on RoboTwin 2.0 benchmark.
$^\dagger$ Denotes the results from our reproduction.}
\label{tab:robotwin}

\small
\setlength{\tabcolsep}{3pt}

\begin{tabular*}{\linewidth}{@{\extracolsep{\fill}}l*{3}{c}@{}}
\toprule
 & In-domain & Out-of-domain & Avg \\
\midrule

\multicolumn{4}{l}{\textit{VLA baselines}} \\
$\pi_0$~\cite{P02025} & 46.42 & 16.34 & 31.38 \\
$\pi_{0.5}$~\cite{P052025} & 70.70 & 46.00 & 58.35 \\
X-VLA~\cite{XVLA2026} & 70.00 & 39.00 & 54.50 \\
ABot-M0~\cite{ABotM02026} & 57.40 & 30.36 & 43.88 \\
\midrule

\multicolumn{4}{l}{\textit{WAM baselines}} \\
LingBot-VA~\cite{Causal2026} & 80.70 & 34.60 & 57.65 \\
Fast-WAM~\cite{FastWAM2026} & 77.80 & 1.90 & 39.85 \\
$\mu_0^\dagger$~\cite{M02026} & 23.88 & 2.90 & 13.39 \\
ImageWAM~\cite{ImageWAM2026} & 84.40 & 18.30 & 51.35 \\
4D-WAM~\cite{4DWAM2026} & 81.50 & 41.80 & 61.65 \\
\midrule

\textbf{\nickname{} (Ours)} & \textbf{86.68} & \textbf{61.24} & \textbf{73.96} \\
\bottomrule
\end{tabular*}\vspace{-0.3cm}
\end{table}

\subsubsection{Evaluation on LIBERO}
LIBERO~\cite{LIBERO2023} is a comprehensive benchmark covering 40 manipulation tasks across four suites. Following the data-filtering protocol of OpenVLA~\cite{OpenVLA2025},
we post-train a single model on 1,693 filtered demonstrations
pooled from all four suites and evaluate it also under both in-domain and out-of-domain settings: 
1) \textbf{In-domain:} This is the standard LIBERO ~\cite{LIBERO2023} evaluation setting, including 50 trials per task with a total of 2,000 trials under the default environment configuration. 
2) \textbf{Out-of-domain:} Without any additional fine-tuning, the same policy model is transferred to LIBERO-Plus~\cite{LIBEROPlus2026} and tested across 10,030 trials spanning seven types of environmental and instruction perturbations.

\textbf{Results \& Analysis:} 
As reported in Table~\ref{tab:libero}, since LIBERO-Plus introduces more diverse environmental shifts and instruction variations, the generalization advantage of our model becomes particularly prominent in the out-of-domain setting, where \nickname{} achieves a 90.0\% success rate, surpassing the best baseline by a large margin. These gains verify the robustness of \nickname{} against diverse environmental and instruction variations. Meanwhile, in the in-domain setting, \nickname{} also maintains a competitive result. Per-suite results are provided in Appendix \ref{app:libero}.

\begin{table}[t]
\centering
\setlength{\abovecaptionskip}{ 2 pt}
\caption{Success rates (\%) on LIBERO benchmark.}
\label{tab:libero}
\small
\setlength{\tabcolsep}{3pt}

\begin{tabular*}{\linewidth}{@{\extracolsep{\fill}}l*{2}{c}@{}}
\toprule
 & In-domain & Out-of-domain \\
\midrule

\multicolumn{3}{l}{\textit{VLA baselines}} \\
$\pi_0$~\cite{P02025} & 94.4 & 53.6 \\
$\pi_{0.5}$~\cite{P052025} & 96.9 & 84.4 \\
X-VLA~\cite{XVLA2026} & 98.1 & 71.4 \\
ABot-M0~\cite{ABotM02026} & 98.6 & 80.5 \\
Track4Action~\cite{wang2026track4action} & 97.0 & 82.3 \\
\midrule

\multicolumn{3}{l}{\textit{WAM baselines}} \\
Fast-WAM~\cite{FastWAM2026} & 97.6 & 51.5 \\
LaMP~\cite{LaMP2026} &  98.3 & 79.3 \\
Being-H0.7~\cite{luo2026beingh07} & \textbf{99.2} & 82.1 \\
World Pilot~\cite{lin2026worldpilot} & 98.5 & 84.7 \\
ImageWAM~\cite{ImageWAM2026} & 98.4 & 83.1 \\
4D-WAM~\cite{4DWAM2026} & 98.6 & 71.0 \\
$\pi_{0.5}$ + JEPA Obj.~\cite{JEPAWAM2026} & 97.8 & 86.3 \\
\midrule

\textbf{\nickname{} (Ours)} & 98.8 & \textbf{90.0} \\
\bottomrule
\end{tabular*} \vspace{-0.3cm}
\end{table}

\subsubsection{Evaluation on RoboCasa24}
RoboCasa24~\cite{RoboCasa2024} contains 24 kitchen manipulation tasks. We follow Cosmos Policy~\cite{Cosmos2026} to conduct post-training using our pretrained model on 50 demonstrations per task across 24 tasks, and evaluate it over 50 trials per task across three random seeds for a total of 3,600 evaluation trials.

\textbf{Results \& Analysis:} 
As shown in Table~\ref{tab:robocasa}, \nickname{} establishes a new state-of-the-art success rate of 70.7\% on RoboCasa24, outperforming the best VLA baseline at 54.0\% and the WAM baseline at 67.1\% by clear margins. These results confirm the effectiveness of \nickname{} across diverse manipulation skills and complex kitchen scenes. Detailed results are available in Appendix \ref{app:robocasa}.

\begin{table}[t]
\centering
\setlength{\abovecaptionskip}{ 2 pt}
\caption{Success rates (\%) on RoboCasa24 benchmark.
$^\dagger$ Denotes the results from our reproduction.}
\label{tab:robocasa}
\small
\setlength{\tabcolsep}{3pt}
\begin{tabular*}{\linewidth}{@{\extracolsep{\fill}}l*{1}{c}@{}}
\toprule
 & SR \\
\midrule
\multicolumn{2}{l}{\textit{VLA baselines}} \\
$\pi_0$~\cite{P02025} & 42.4 \\
$\pi_{0.5}$~\cite{P052025} & 41.4 \\
ABot-M0~\cite{ABotM02026} & 54.0 \\

\midrule
\multicolumn{2}{l}{\textit{WAM baselines}} \\
Cosmos Policy~\cite{Cosmos2026} & 67.1 \\
Being-H0.7~\cite{luo2026beingh07} & 62.1 \\
World Pilot~\cite{lin2026worldpilot} & 65.5 \\
$\mu_0^\dagger$~\cite{M02026} & 36.1 \\

\midrule
\textbf{\nickname{} (Ours)} & \textbf{70.7} \\
\bottomrule
\end{tabular*}\vspace{-0.3cm}
\end{table}

\begin{figure*}[t]
\centering
\includegraphics[width=1.0\linewidth]{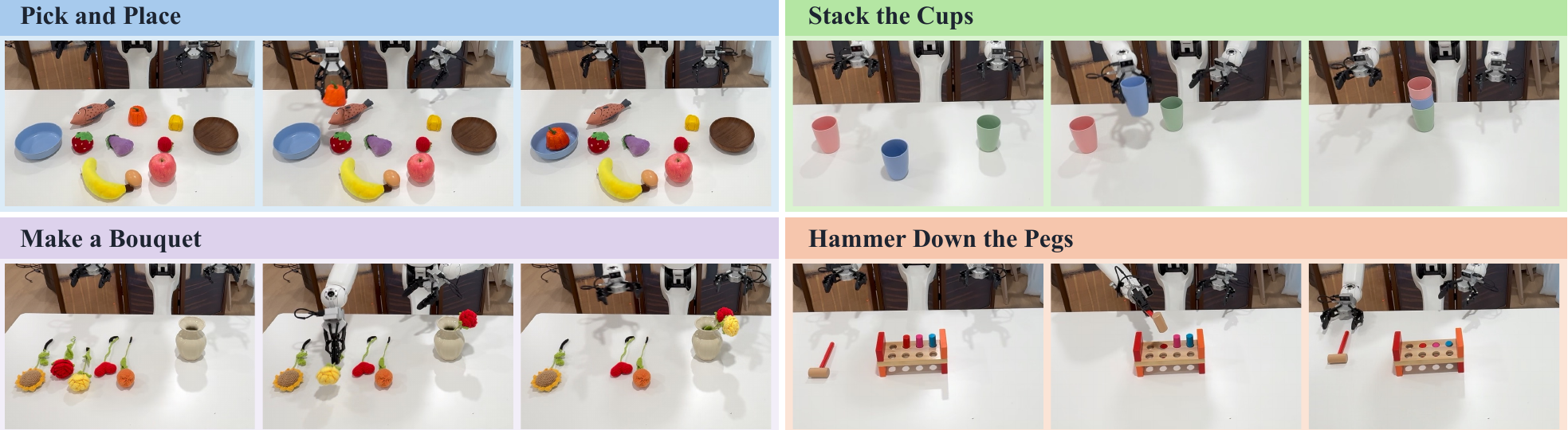}
\vskip -0.1in
\caption{An illustration of real-world experiments.}
\label{fig:real_world}
\vspace{-10pt}
\end{figure*}

\subsection{Evaluation on Real-world Tasks}
We conduct real-world experiments on an Astribot S1 robot equipped with two 7-DoF arms, one head-mounted camera, and two wrist-mounted cameras. As illustrated in Figure~\ref{fig:real_world}, we evaluate our method on four manipulation tasks:
\begin{itemize}[leftmargin=*, noitemsep, topsep=2pt]
    \item \textbf{Pick and Place:} Grasping a specified object from a cluttered scene and placing it onto a target plate.
    \item \textbf{Stack Cups:} Stacking three colored cups in a specified color order.
    \item \textbf{Make a Bouquet:} Selecting specified crocheted flowers out of five categories and arranging them in a vase.
    \item \textbf{Hammer Pegs:} Using a hammer to strike upright wooden pegs flush into the base.
\end{itemize}

For each task, we collect 400 demonstrations for post-training and conduct 24 evaluation trials covering multiple task variations. Table~\ref{tab:real-robot} shows the comparison against two competitive baselines. Our method consistently outperforms all baselines. Detailed descriptions of the tasks and additional analyses are provided in Appendix~\ref{app:real}.

\begin{table}[t]
\centering
 \setlength{\abovecaptionskip}{ 2 pt}
\caption{Success rates (\%) on four real-world manipulation tasks.}
\label{tab:real-robot}

\small
\setlength{\tabcolsep}{3pt}
\begin{tabular*}{\linewidth}{@{\extracolsep{\fill}}lccc@{}}
\toprule
Task & $\mu_0$\cite{M02026} & $\pi_{0.5}$\cite{P052025} & \textbf{\nickname{} (Ours)} \\
\midrule
Pick and Place & 20.83 & 54.17 & \textbf{75.00} \\
Stack Cups    & 16.67 & 62.50 & \textbf{70.83}\\
Make a Bouquet&  8.33 & 33.33 & \textbf{37.50} \\

Hammer Pegs      &  0.00 & 33.33 & \textbf{66.67} \\
\midrule
\textit{mean}       & 11.46 & 45.83 & \textbf{62.50} \\
\bottomrule
\end{tabular*}\vspace{-0.3cm}
\end{table}

\subsection{Analysis of Motion Scaling and Robustness}
\label{sec:analysis}
\subsubsection{Scaling Trend}
A key question for our spatiotemporal motion representation is whether it can be effectively scaled up to improve motion modeling. To examine this scalability, we conduct two experiments using the pretraining data along two axes: 1) increasing the training compute budget, and 2) scaling up the parameters of the motion expert.

\begin{figure}[t]
\setlength{\abovecaptionskip}{ 2 pt}
\centering
\centerline{\includegraphics[width=0.8\linewidth]{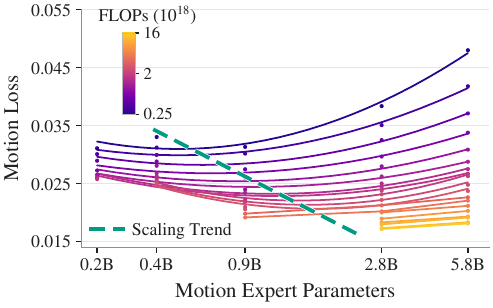}}
\caption{IsoFLOPs curves across model capacities, where the optimal loss points for all compute budgets form a linear trend.}
\label{fig:model_scale}\vspace{-0.3cm}
\end{figure}

As shown in Figures \ref{fig:scaling}\&\ref{fig:model_scale}, the training loss exhibits clear log-linear scaling trends across both axes. For each model in Figure~\ref{fig:scaling}, the minimum training loss decreases log-linearly as compute expands. For each compute budget in Figure~\ref{fig:model_scale}, a specific model capacity achieves the best optimization, and the lowest loss points across all compute budgets also form a log-linear trend. Notably, even at the largest compute budget and model size, the linear trend still continues, suggesting that further scaling yields more performance gains. These results confirm that our spatiotemporal motion representation can be effectively scaled up with both compute and model capacity. Due to resource constraints, we adopt the 2.8B version in main experiments.

\subsubsection{Motion Robustness}

\begin{table}[t]
\centering
\setlength{\abovecaptionskip}{2pt}
\caption{Trajectory reconstruction error (mm) under varying relative noise levels across different motion representations.}
\label{tab:noise}
\small
\resizebox{0.9\linewidth}{!}{%
\begin{tabular}{lccccc}
\toprule
 & 20\% & 40\% & 60\% & 80\% & 100\% \\
\midrule
\multicolumn{2}{l}{\textit{Latent Motion}} \\
1024-dim & 13.21 & 13.25 & 13.32 & 13.42 & 13.55 \\
512-dim  & 14.54 & 14.63 & 14.76 & 14.95 & 15.21 \\
\midrule
\multicolumn{2}{l}{\textit{Explicit Motion}} \\
3D coordinates    & 16.26 & 32.51 & 48.77 & 65.03 & 81.28 \\
\bottomrule
\end{tabular}}\vspace{-0.6cm}
\end{table}

Our motion representation exists in a high-dimensional latent space rather than in 3D coordinates, which we find improves robustness. To verify this, we conduct analyses under controlled perturbations. Specifically, we randomly sample 10 trials from each task in RoboTwin 2.0 to get 500 object trajectories. We first tokenize the videos into latent motion representations and inject random Gaussian noise into both the latent features and the explicit 3D trajectory coordinates, scaling the noise magnitude proportionally to the $L_2$ norm of each respective representation. Lastly, we decode the perturbed representations back into 3D space and compute the absolute reconstruction error.

\begin{figure}[t]
\setlength{\abovecaptionskip}{ 2 pt}
\centering
  \centerline{\includegraphics[width=1\linewidth]{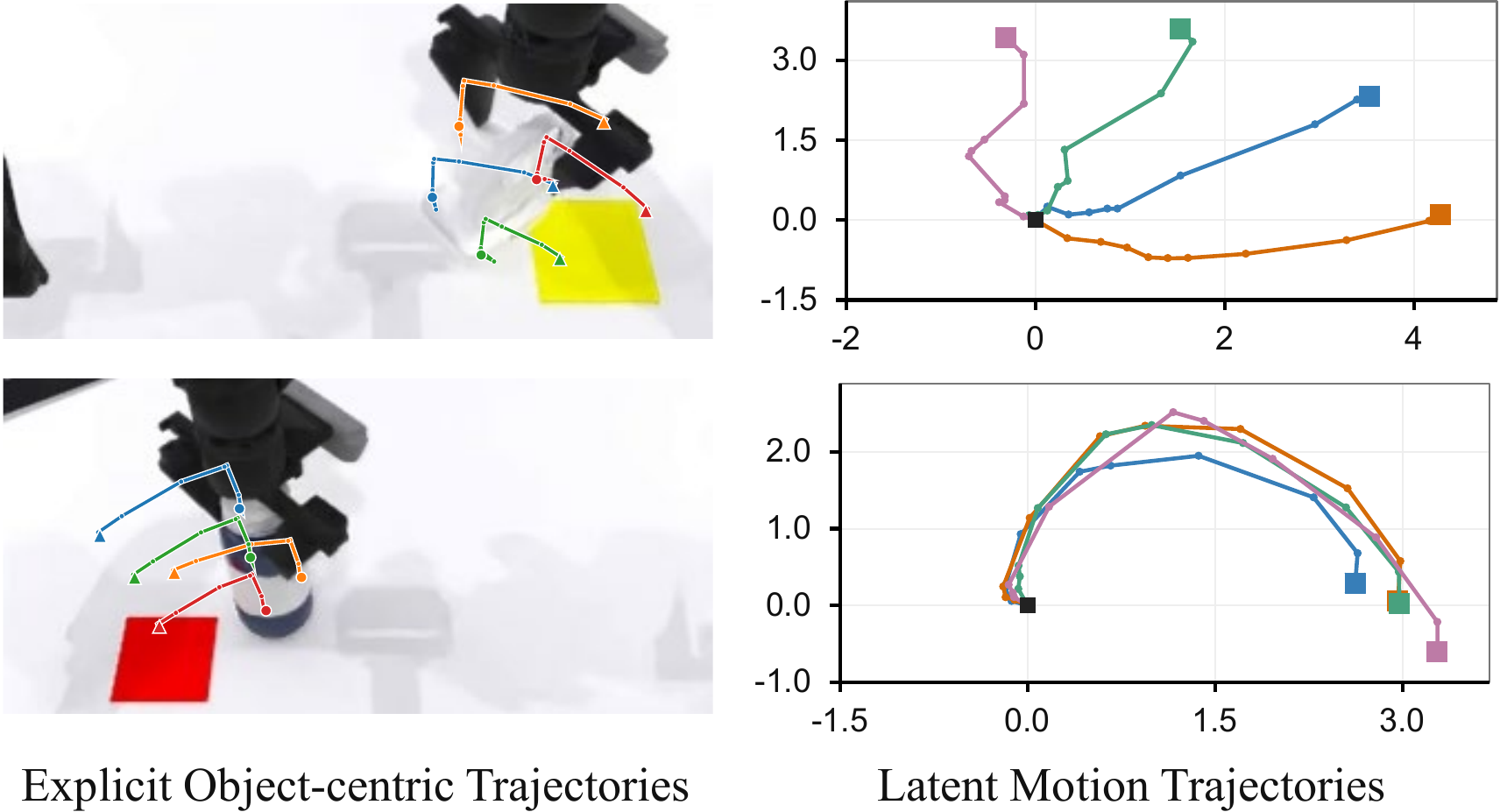}}
    \caption{Trajectory smoothness in explicit and latent space.}
    \label{fig:robust}\vspace{-0.1cm}
\end{figure}

As shown in Table~\ref{tab:noise}, our latent motion representation is substantially less sensitive to feature perturbations than explicit 3D coordinates. We attribute this to the fact that high-dimensional features decompose complex 3D spatial variations into a combination of multiple learned bases, thereby projecting sharp spatial fluctuations into smooth, low-frequency variations in the latent space. Furthermore, comparing the 1024-dim and 512-dim latent features illustrates that this basis decomposition and smoothing effect strengthens as the feature dimension increases, yielding lower reconstruction errors under noise.
Figure~\ref{fig:robust} visually compares the explicit 3D trajectories and PCA-projected latent motion trajectories, revealing that sharp variations in 3D space become flatter in the latent space, thereby confirming the robustness of our latent motion representations.

\subsubsection{Benefits from Motion to Action}
\begin{figure}[t]
\setlength{\abovecaptionskip}{ 2 pt}
\centering
\centerline{\includegraphics[width=1\linewidth]{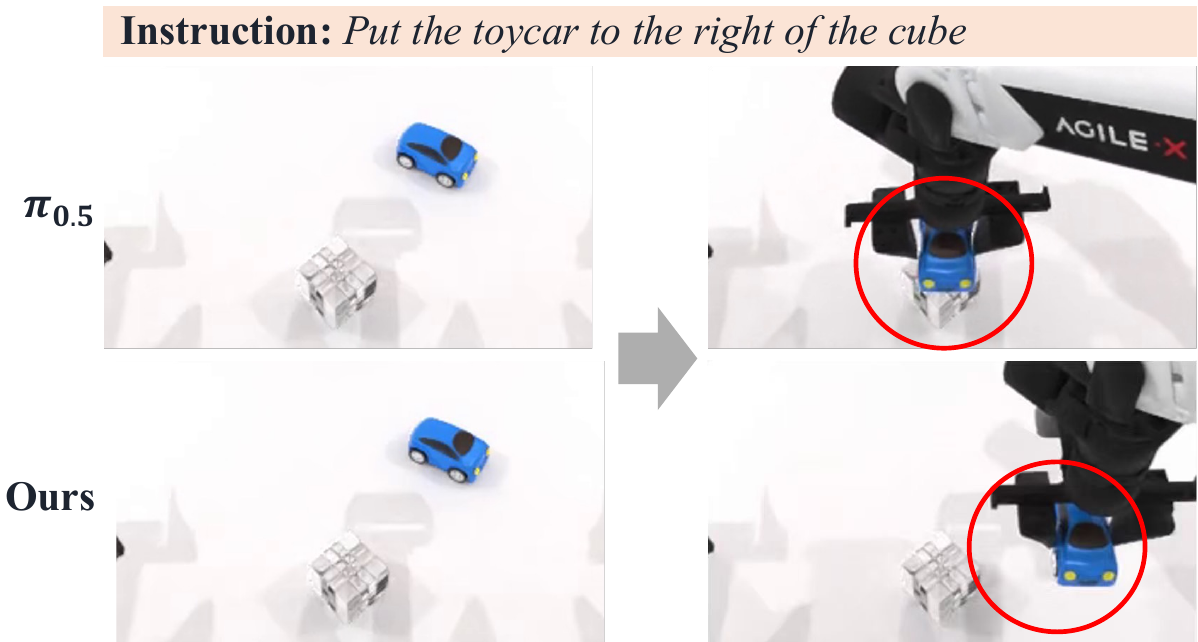}}
    \caption{Comparison of generated manipulation trajectories.}
    \label{fig:benefit}\vspace{-0.4cm}
\end{figure}

The second question is how our scalable motion representations truly benefit embodied manipulation. To investigate this, we compare manipulation trajectories produced by our method and $\pi_{0.5}$, as our model is built on it. The qualitative examples in Figure~\ref{fig:benefit} show that our method predicts object placement positions more accurately, guiding the policy toward successful task execution. Furthermore, the motion pretraining ablation studies in Table~\ref{tab:abl} quantitatively validate that scaling motion pretraining yields significant improvements on embodied manipulation. Additional analyses are provided in Appendix \ref{app:analyse}.

\subsection{Ablation Study}
We conduct ablation studies on RoboTwin 2.0 to analyze the effectiveness of each component in \nickname{}, reporting out-of-domain success rates in Table~\ref{tab:abl}.

\noindent\textbf{(1) Replacing Latent Motion with Explicit Coordinates:}
To assess the contribution of latent motion representations, we bypass the motion tokenizer and train the motion expert to predict explicit 3D trajectories directly.

\noindent\textbf{(2) Replacing the 3D Backbone with a Video Backbone:}
To evaluate the contribution of spatiotemporal features, we replace the 3D foundation backbone \cite{Deja2026} with a video encoder from Wan2.2~\cite{wan2025}, keeping all others unchanged.

\noindent\textbf{(3) Without Motion Pretraining:}
To evaluate the effectiveness of motion pretraining, we randomly initialize the motion expert and post-train it on RoboTwin 2.0.

\noindent\textbf{(4) Removing the Motion Expert:}
To assess the contribution of the motion expert, we remove it entirely and evaluate the remaining action policy on RoboTwin 2.0.

\noindent\textbf{(5) Removing Motion-Action Attention:}
To examine the role of interaction between the two experts, we disable attention between the motion and action experts.

\noindent\textbf{(6)--(8) Scaling the Motion Expert:}
To investigate scaling behavior, we evaluate pretrained motion experts with 0.4B, 0.9B, and 2.8B parameters on RoboTwin 2.0.

\textbf{Analysis:}
Table~\ref{tab:abl} shows that latent motion representations and spatiotemporal features substantially improve manipulation performance. Motion pretraining yields further gains that scale with the size of the motion expert. Conversely, removing either the motion expert or joint motion-action attention degrades performance, confirming the importance of both motion modeling and cross-expert interaction. Additional ablations are provided in Appendix~\ref{app:abl}.

\begin{table}[t]
\centering
\caption{Ablation results on RoboTwin 2.0, reported as success rates (\%) on out-of-domain evaluation tasks.}
\label{tab:abl}
\vspace{-0.2cm}
\small
\setlength{\tabcolsep}{8pt}
\renewcommand{\arraystretch}{1.10}

\begin{tabular}{lc}
\toprule
 & SR \\
\midrule

\multicolumn{1}{l}{\textbf{Model Designs:}} \\
(1) Replacing latent motion as explicit coordinates      & 54.04 \\
(2) Replace 3D backbone as video backbone               & 54.82 \\
(3) Without motion pretraining                          & 55.96 \\
(4) Removing the Motion Expert                             & 46.00 \\
(5) Removing motion-action attention              & 58.86 \\
\midrule

\multicolumn{2}{l}{\textbf{Motion Expert Scale:}} \\
(6) 0.4B motion expert        & 57.78 \\
(7) 0.9B motion expert        & 60.14 \\
(8) 2.8B motion expert          & \textbf{61.24} \\

\midrule
\textbf{Full model (2.8B)} & \textbf{61.24} \\

\bottomrule
\end{tabular} \vspace{-0.3cm}
\end{table}

\section{Conclusion}
In this paper, we introduced \nickname{}, a scalable framework that advances embodied intelligence by shifting from redundant pixel synthesis to spatiotemporal, object-centric motion modeling. By combining a 3D-grounded motion tokenizer, an action-free pretraining paradigm across heterogeneous videos, and joint motion-action post-training, our approach unifies manipulation data without cross-embodiment alignment. Our experiments confirm that object-centric motion generation exhibits predictable empirical scaling laws and substantially boosts downstream robot policy generalization across simulated and real-world benchmarks. Ultimately, our work establishes a robust foundation for generalist agents capable of reasoning about and acting upon the physical world at scale.
Future work will extend these scalable motion priors to broader open-world environments and long-horizon manipulation tasks.

\clearpage

\noindent\textbf{LLM Usage Statement}:
We use ChatGPT and Codex to assist with English language editing and code debugging.

{\small
\bibliographystyle{ieeenat_fullname}
\bibliography{main}}


\clearpage
\appendix
\clearpage
\setcounter{page}{1}
\maketitlesupplementary

\section{Network Architectures}
\label{app:arch}

This section details the architectures of the motion tokenizer, motion expert, and action expert in \nickname{}.

\subsection{Motion Tokenizer}
\label{app:arch:tokenizer}
\begin{figure*}[t]
    \centering
    \includegraphics[width=\textwidth]{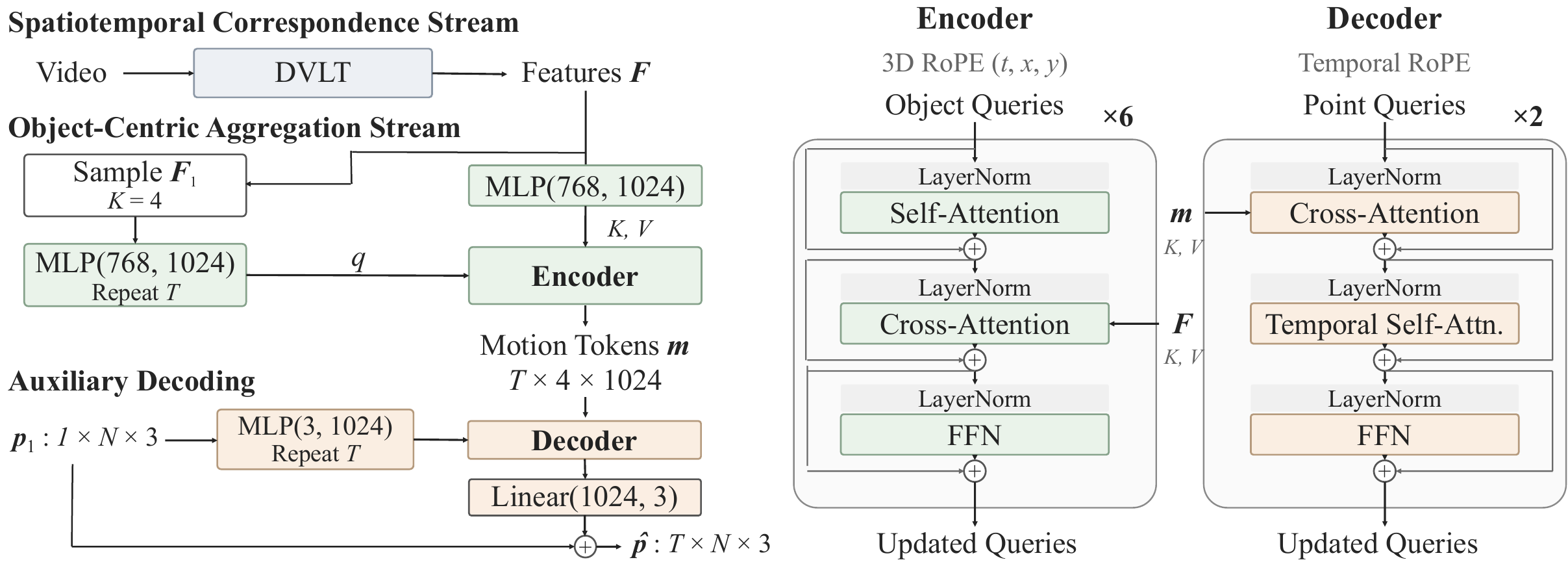}\vspace{-0.2cm}
    \caption{Motion tokenizer architecture. Two-stream encoding aggregates video features into object-centric motion latents, and auxiliary decoding reconstructs 3D object trajectories from these latents and initial point coordinates.}
    \label{fig:tokenizer_architecture} \vspace{-0.2cm}
\end{figure*}
Figure~\ref{fig:tokenizer_architecture} details the motion tokenizer, with two-stream encoding and auxiliary decoding.

\textbf{Spatiotemporal Correspondence Stream}:
This stream aims to extract spatiotemporal features from video data using a 3D foundation model. Adopting the recurrent DVLT framework~\cite{Deja2026}, we freeze the pretrained backbone $\boldsymbol{\mathcal{F}}_{\mathrm{geo}}$ to process the full video clip $\mathcal{V}$ of $T$ frames and iteratively update its patch features. We take the patch features after 12 recurrent steps as the spatiotemporal feature maps $\boldsymbol{F}$ defined in Equation~\eqref{eq:tracking_features}, with a feature dimension of 768. This stream is kept completely frozen and requires no training.

\textbf{Object-Centric Aggregation Stream}:
As shown in Figure~\ref{fig:tokenizer_architecture}, this stream employs a 6-block Transformer encoder $\boldsymbol{\mathcal{E}}$ to aggregate the extracted spatiotemporal feature maps into $K=4$ latent motion tokens per frame. Given $K$ pixels sampled within the initial object masks, we initialize object queries $\boldsymbol{q}$ with their corresponding features from the initial-frame feature map $\boldsymbol{F}_1$. These queries are projected to 1024 dimensions and repeated across $T$ frames, while the full spatiotemporal feature sequence is projected to the same feature dimension to serve as keys and values. Each block updates the queries through self-attention, cross-attention, and a feed-forward network in sequence. Equipped with 3D RoPE\footnote{Jianlin Su et al. RoFormer: Enhanced Transformer with Rotary Position Embedding. \emph{Neurocomputing}, 2024.} over time $t$ and image coordinates $(x,y)$ to provide relative spatial and temporal cues across the full feature sequence, $\boldsymbol{\mathcal{E}}$ outputs the motion tokens $\boldsymbol{m}$, each with 1024 dimensions.

\textbf{Auxiliary Decoding}:
We introduce a Transformer decoder $\boldsymbol{\mathcal{D}}$ with two blocks to reconstruct 3D object trajectories from the motion tokens during training. The initial 3D coordinates $\boldsymbol{p}_1$ of $N$ object points are embedded into 1024 dimensions and repeated across $T$ frames to form point queries. Incorporating temporal RoPE, each block updates these queries through cross-attention to the motion tokens $\boldsymbol{m}$ from all frames, temporal self-attention independently for each point, and a feed-forward network in sequence. A linear head maps the updated queries to 3D displacements, which are added to the initial coordinates $\boldsymbol{p}_1$ to obtain the reconstructed trajectories $\hat{\boldsymbol{p}}$ across all frames.

\subsection{Motion and Action Experts}
\label{app:arch:experts}

\begin{figure}[t]
\setlength{\abovecaptionskip}{ 2 pt}
\centering
\centerline{\includegraphics[width=1.0\linewidth]{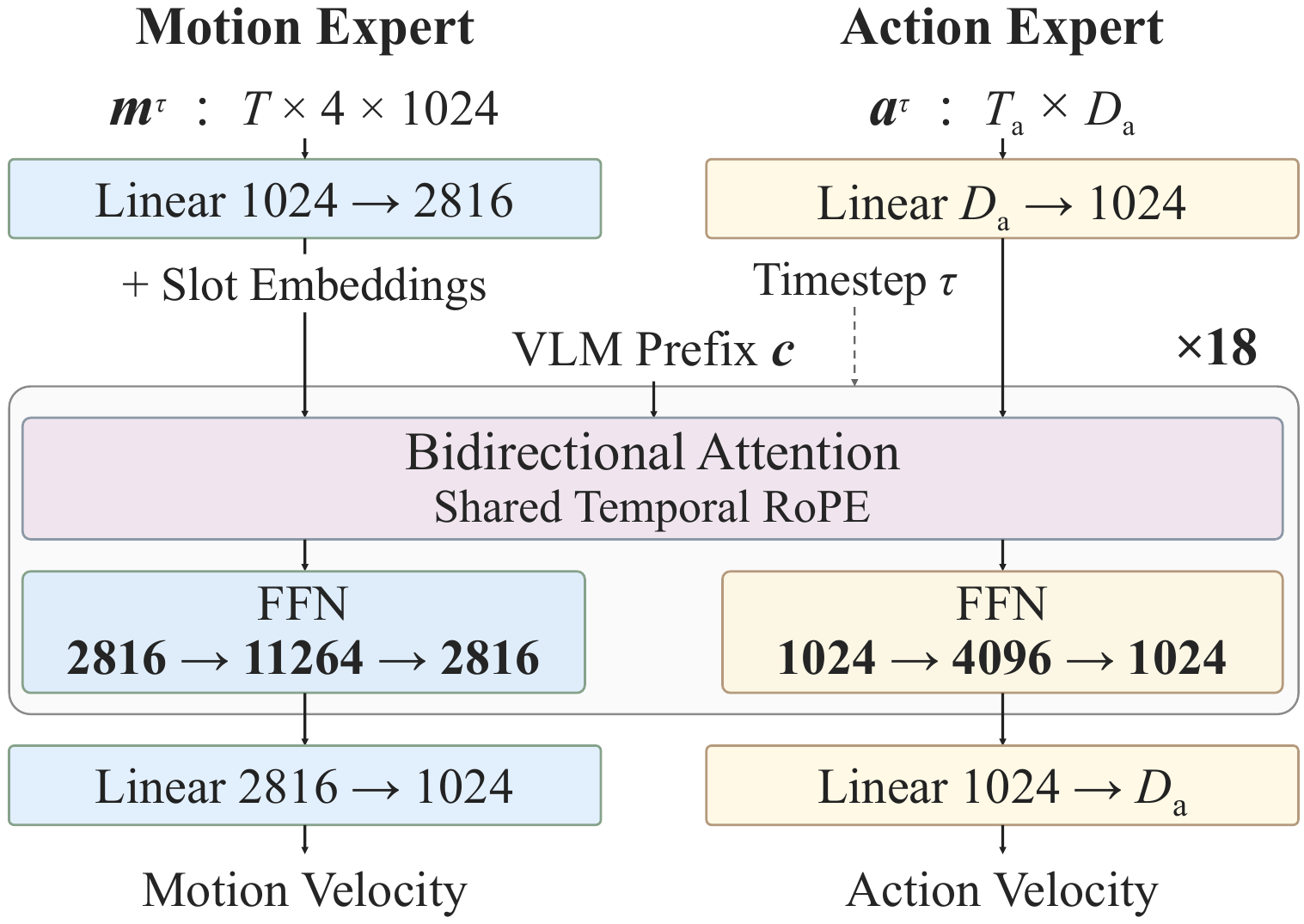}}
\caption{Motion expert and action expert architecture.}
\label{fig:experts}\vspace{-0.3cm}
\end{figure}

As shown in Figure \ref{fig:experts}, the motion and action experts share the same Transformer architecture with different parameters and hidden widths of 2816 and 1024, modeling latent object motion and robot actions, respectively. Following $\pi_{0.5}$~\cite{P052025}, both experts operate within a flow-matching framework, conditioning on the flow timestep $\tau$ and the vision-language context $\boldsymbol{c}$ from the PaliGemma VLM backbone\footnote{Lucas Beyer et al. PaliGemma: A versatile 3B VLM for transfer. \emph{arXiv:2407.07726}, 2024.}  to predict velocity fields for noisy motion tokens $\boldsymbol{m}^{\tau}$ spanning $T$ frames and noisy action chunks $\boldsymbol{a}^{\tau}$ containing $T_{\mathrm{a}}$ actions, each with $D_{\mathrm{a}}$ dimensions. During joint post-training and inference, the two experts interact across all 18 Transformer blocks via bidirectional attention over $\boldsymbol{c}$ and concatenated motion-action tokens, employing shared temporal RoPE for cross-stream alignment and learned slot embeddings shared across time to distinguish the four motion slots.

\section{Pretraining Data Construction}
\label{app:data}
This section details the motion corpus constructed from heterogeneous video data for tokenizer training and motion expert pretraining. We first describe the availability of data annotations, then introduce our automatic annotation pipeline for constructing 3D object trajectories for unannotated data.

\subsection{Availability of Data Annotations}
Table~\ref{tab:data_composition} summarizes the 14 source subsets
in our motion corpus, covering human demonstrations, real-world
robot trajectories, and simulated rollouts.
These datasets can be categorized as annotated and unannotated ones:

\textbf{Annotated Datasets}:
For HOI4D~\cite{HOI4D2022}, TACO~\cite{TACO2024}, and HOT3D~\cite{HOT3D2025}, the datasets provide geometric annotations, including object pose sequences, depth maps, object masks, and camera parameters.
For RoboTwin~\cite{RoboTwin2026}, LIBERO~\cite{LIBERO2023}, and RoboCasa~\cite{RoboCasa2024}, we obtain these annotations by re-rendering the demonstrations in simulation. With such geometry annotations, we first sample points within the initial object masks and back-project them into 3D space using the initial depth map and camera intrinsics.
We then propagate the sampled points using the pose sequence of the corresponding object, keeping their positions fixed in its local coordinate system.
Finally, we transform the resulting trajectories into the first-frame camera coordinate system.

\textbf{Unannotated Datasets}:
For EgoDex~\cite{EgoDex2026}, Xperience~\cite{Xperience10M2026}, DROID~\cite{DROID2024}, and HD-EPIC~\cite{HDEPIC2025}, we reuse the 3D object trajectory annotations released by MolmoMotion~\cite{zhang2026molmomotion}.
We also reuse the 3D object trajectory annotations from ObjectForesight~\cite{ObjectForesight2026}, which are constructed from EPIC-KITCHENS-100\footnote{Dima Damen et al. Rescaling Egocentric Vision: Collection, Pipeline and Challenges for EPIC-KITCHENS-100. \emph{IJCV}, 2022.} videos.

For AgiBot~\cite{AgiBot2025}, Bridge~\cite{BridgeData2023}, and RoboMIND~\cite{RoboMIND2025}, we generate trajectories using our automatic annotation pipeline, described in Section~\ref{app:data:generation}.

\begin{table}[!ht]
\centering
\small
\setlength{\tabcolsep}{4pt}
\caption{Data sources and statistics of the motion corpus.}\vspace{-0.2cm}
\label{tab:data_composition}
\begin{tabular*}{\linewidth}{@{\extracolsep{\fill}}lrr@{}}
\toprule
Source & Hours & Count \\
\midrule
\multicolumn{3}{@{}l}{\textit{Human demonstrations (clips)}} \\
EgoDex~\cite{EgoDex2026} & 54.59 & 159{,}072 \\
Xperience~\cite{Xperience10M2026} & 78.96 & 131{,}960 \\
ObjectForesight~\cite{ObjectForesight2026} & 16.94 & 34{,}286 \\
HD-EPIC~\cite{HDEPIC2025} & 5.72 & 17{,}227 \\
HOI4D~\cite{HOI4D2022} & 7.61 & 6{,}276 \\
TACO~\cite{TACO2024} & 4.36 & 4{,}354 \\
HOT3D~\cite{HOT3D2025} & 3.66 & 4{,}112 \\
\textbf{Human subtotal} & \textbf{171.84} & \textbf{357{,}287} \\
\midrule
\multicolumn{3}{@{}l}{\textit{Real-world robot trajectories (clips)}} \\
AgiBot~\cite{AgiBot2025} & 58.96 & 77{,}759 \\
Bridge~\cite{BridgeData2023} & 29.49 & 41{,}047 \\
DROID~\cite{DROID2024} & 8.67 & 27{,}055 \\
RoboMIND~\cite{RoboMIND2025} & 13.14 & 20{,}463 \\
\textbf{Robot subtotal} & \textbf{110.26} & \textbf{166{,}324} \\
\midrule
\multicolumn{3}{@{}l}{\textit{Simulation (episodes)}} \\
RoboCasa~\cite{RoboCasa2024} & 54.89 & 16{,}845 \\
LIBERO~\cite{LIBERO2023} & 11.71 & 5{,}614 \\
RoboTwin~\cite{RoboTwin2026} & 7.67 & 2{,}500 \\

\textbf{Simulation subtotal} & \textbf{74.27} & \textbf{24{,}959} \\
\midrule
\textbf{Total (14 sources)} & \textbf{356.37} & \textbf{548{,}570} \\
\bottomrule
\end{tabular*}\vspace{-0.3cm}
\end{table}

\subsection{Automatic Annotation Pipeline}
\label{app:data:generation}

For videos without 3D trajectory annotations, we generate 3D object trajectories through the following five steps.
Steps~4 and~5 also apply to annotations obtained from the other data sources.

\begin{itemize}

\item[--] \textbf{Step \#1: Object grounding.} We first extract object masks from the task description to identify the manipulated objects.
We query SAM~3\footnote{Nicolas Carion et al. SAM 3: Segment Anything with Concepts. \emph{ICLR}, 2026.}
 separately for each object, using its phrase as a text prompt to obtain the corresponding mask.
We propagate the resulting masks across the video.
Finally, we filter out unreliable masks based on their size and persistence across frames.

\item[--] \textbf{Step \#2: Temporal segmentation.} 
Object motion often occupies only part of a video. To avoid redundant processing over near-static intervals, we detect dynamic motion segments from frame-to-frame changes in the object masks. We filter out near-static frames and retain only these dynamic segments, dividing them into clips for subsequent point sampling and 3D tracking.

\item[--] \textbf{Step \#3: 3D tracking.}
For each clip, we first erode the initial object masks to exclude pixels near their boundaries, then use all remaining pixels as tracking points.
Following TraceGen~\cite{TraceGen2026}, we obtain per-frame depth, camera intrinsics, and camera poses from SpatialTrackerV2\footnote{Yuxi Xiao et al. SpatialTrackerV2: Advancing 3D Point Tracking with Explicit Camera Motion. \emph{ICCV}, 2025.}
.
We provide these estimates, the RGB clip, and the initial 2D point coordinates to TAPIP3D~\cite{zhang2026tapip3d} to predict 3D point trajectories and per-frame point visibility.

\item[--] \textbf{Step \#4: Clip filtering.}
To ensure sufficient supervision for training the motion tokenizer, we first discard clips containing fewer than 16 point trajectories.
Following prior work~\cite{zhang2026molmomotion,M02026}, we remove near-static clips. 
We retain a clip only if more than half of its tracked points have a spatial extent greater than 10.

\item[--] \textbf{Step \#5: Training data construction.}
For each filtered clip, we apply a sliding window to construct training data. Each window contains $T=11$ video frames selected at a source-specific temporal interval, together with the corresponding 3D trajectory positions.  
These windows are served as training data. The resulting frame window and initial object masks are used to extract motion tokens, while the corresponding 3D trajectories provide reconstruction supervision for the auxiliary decoder.

\end{itemize}

\section{Training of Motion Tokenizer}
\label{app:token}

We describe the motion tokenizer training procedure, the training objective, supervision, and configurations.

\textbf{Training Objective and Supervision}:
We train the motion tokenizer on the corpus described in Section~\ref{app:data}, using the trajectory reconstruction objective in Equation~\eqref{eq:rep_loss}.
For each training sample, we use 32 object points as reconstruction targets.

\textbf{Training Configuration}:
We randomly initialize the motion encoder $\boldsymbol{\mathcal{E}}$ and auxiliary decoder $\boldsymbol{\mathcal{D}}$, while keeping the pretrained DVLT backbone frozen throughout training.
We jointly optimize the encoder and decoder using AdamW with a shared learning rate of $10^{-4}$, linearly warmed up over the first 1,000 updates.
We train for 50,000 updates with a global batch size of 256.
Table~\ref{tab:tokenizer_training} summarizes the model and optimization configurations.
After training, we discard the auxiliary decoder and freeze the trained motion encoder for subsequent motion expert pretraining.

\begin{table}[!ht]
\centering
\small
\setlength{\tabcolsep}{3pt}
\caption{Training configuration of the motion tokenizer.}\vspace{-0.2cm}
\label{tab:tokenizer_training}
\begin{tabular}{@{}p{0.55\linewidth}p{0.41\linewidth}@{}}
\toprule
Setting & Value \\
\midrule
\multicolumn{2}{@{}l}{\textit{Input and supervision}} \\
Image resolution & $224\times224$ \\
Video frames $T$ & 11 \\
Queries per frame $K$ & 4 \\
Motion token dimension $C_{\mathrm{m}}$ & 1024 \\
Reconstruction points per sample & 32 \\
\midrule
\multicolumn{2}{@{}l}{\textit{Model architecture}} \\
Backbone patch size & 14 \\
DVLT recurrent steps & 12 \\
Encoder / decoder layers & 6 / 2 \\
Hidden width $d$ & 1024 \\
FFN intermediate dimension $d_{\mathrm{ff}}$ & 4096 \\
\midrule
\multicolumn{2}{@{}l}{\textit{Optimization}} \\
Optimizer & AdamW \\
Adam coefficients $(\beta_1,\beta_2)$ & $(0.9,0.95)$ \\
Learning rate & $10^{-4}$ \\
Warmup updates & $1{,}000$ \\
Learning rate after warmup & Constant \\
Global batch size & 256 \\
Training updates & $50{,}000$ \\
Weight decay & $0.01$ \\
Gradient clipping norm & $1.0$ \\
Mixed precision & BF16 \\
\bottomrule
\end{tabular}\vspace{-0.3cm}
\end{table}

\section{Pretraining of Motion Expert}
\label{app:pretrain}

We describe the pretraining procedure of the motion expert, which learns to generate motion representations conditioned on visual observations and language instructions. We detail the training objective, supervision, and training configuration below.

\textbf{Training Objective and Supervision}:
We pretrain the motion expert on the same corpus used for motion tokenizer training, as described in Section~\ref{app:data}.
The motion expert is conditioned on the initial image and language instruction through a VLM initialized from $\pi_{0.5}$~\cite{P052025}.
We optimize the motion expert using the flow-matching objective in Equation~\eqref{eq:motion_pretrain}.
We use the frozen motion tokenizer to extract motion tokens as supervision for the motion expert.

\textbf{Training Configuration}:
We randomly initialize the motion expert, while keeping both the pretrained motion tokenizer and the conditioning VLM frozen throughout training.
We optimize only the motion expert using AdamW with a learning rate of $10^{-4}$, linearly warmed up over the first 1,000 updates.
We train for 50,000 updates with a global batch size of 256.
Table~\ref{tab:motion_pretraining} summarizes the model and optimization configurations.
After pretraining, we use the resulting checkpoint to initialize the motion expert for joint motion-action post-training on downstream tasks.

\begin{table}[!ht]
\centering
\small
\setlength{\tabcolsep}{3pt}
\caption{Pretraining configuration of the motion expert.}\vspace{-0.2cm}
\label{tab:motion_pretraining}
\begin{tabular}{@{}p{0.55\linewidth}p{0.41\linewidth}@{}}
\toprule
Setting & Value \\
\midrule
\multicolumn{2}{@{}l}{\textit{Input and supervision}} \\
Conditioning image resolution & $224\times224$ \\
Motion token time steps $T$ & 11 \\
Motion tokens per frame $K$ & 4 \\
Motion token dimension $C_{\mathrm{m}}$ & 1024 \\
\midrule
\multicolumn{2}{@{}l}{\textit{Model architecture}} \\
Transformer layers & 18 \\
Hidden width $d$ & 2816 \\
FFN intermediate dimension $d_{\mathrm{ff}}$ & 11264 \\
\midrule
\multicolumn{2}{@{}l}{\textit{Optimization}} \\
Optimizer & AdamW \\
Adam coefficients $(\beta_1,\beta_2)$ & $(0.9,0.95)$ \\
Learning rate & $10^{-4}$ \\
Warmup updates & $1{,}000$ \\
Learning rate after warmup & Constant \\
Global batch size & 256 \\
Training updates & $50{,}000$ \\
Weight decay & $10^{-10}$ \\
Gradient clipping norm & $1.0$ \\
Mixed precision & BF16 \\
\bottomrule
\end{tabular}
\end{table}

\section{Post-training\&Evaluation on RoboTwin 2.0}
\label{app:robotwin}
This section describes the evaluation setup and post-training configuration for RoboTwin 2.0. We report per-task in-domain and out-of-domain results, along with additional results under full-data training.
\subsection{Benchmark and Evaluation Setup}
\label{app:robotwin:setup}

RoboTwin 2.0~\cite{RoboTwin2026} contains 50 bimanual manipulation tasks.
We pool 50 demonstrations per task collected under the standard clean configuration to post-train a single policy on 2,500 demonstrations.
The policy receives a head-camera image, two wrist-camera images, robot state, and a language instruction.
For in-domain evaluation, we use the standard clean configuration.
For out-of-domain evaluation, we deploy the same policy under standard randomized environmental perturbations without further tuning.
We conduct 100 trials per task in each setting, totaling 10,000 trials, with the official task-specific execution step limits.

\subsection{Training Details}
\label{app:robotwin:training}

We initialize the motion expert from the pretrained checkpoint described in Section~\ref{app:pretrain}, and initialize the VLM and action expert from $\pi_{0.5}$~\cite{P052025}.
We use the frozen motion tokenizer to precompute motion targets from the head-camera view of each demonstration.
For actions, we use a 14-dimensional representation comprising six joint offsets relative to the initial joint positions of each action chunk and one absolute gripper command per arm.
We apply per-dimension normalization to states and actions using the first and 99th percentiles.
We jointly optimize the VLM, motion expert, and action expert using Equation~\eqref{eq:posttrain_loss}, with $\lambda=0.1$ and the optimization settings in Table~\ref{tab:robotwin_training}.
At inference time, the policy predicts an action chunk of 50 steps and executes the first 20 steps before replanning.

\begin{table}[!ht]
\centering
\small
\setlength{\tabcolsep}{3pt}
\caption{Post-training configuration for RoboTwin 2.0,
LIBERO, and RoboCasa24.}\vspace{-0.2cm}
\label{tab:robotwin_training}
\begin{tabular}{@{}p{0.55\linewidth}p{0.41\linewidth}@{}}
\toprule
Setting & Value \\
\midrule
Image resolution & $224\times224$ \\
Image augmentation & Color jitter \\
Motion loss weight $\lambda$ & $0.1$ \\
\midrule
Optimizer & AdamW \\
Adam coefficients $(\beta_1,\beta_2)$ & $(0.9,0.95)$ \\
Global batch size & 256 \\
Training updates & 30{,}000 \\
Peak / final learning rate & $2.5\!\times\!10^{-5}$ / $2.5\!\times\!10^{-6}$ \\
Learning-rate schedule & Cosine decay \\
Learning-rate warmup updates & 1{,}000 \\
Weight decay & $10^{-10}$ \\
Gradient clipping norm & $1.0$ \\
EMA decay & $0.99$ \\
Mixed precision & BF16 \\
\bottomrule
\end{tabular}
\end{table}

\subsection{Detailed Results}
\label{app:robotwin:results}

Table~\ref{tab:robotwin_pertask} reports per-task in-domain and out-of-domain success rates for policies with and without motion pretraining.
Overall, motion pretraining improves out-of-domain success from 55.96\% to 61.24\%.
At the task level, gains reach 22 points on opening a microwave, 19 on placing a shoe, 18 on hammering, and 17 on lifting a pot.
These improvements across object rotation, transport, and tool use suggest that pretrained motion priors help the policy generalize under environmental changes.

\begin{table*}[!t]
\centering
\caption{Per-task success rates (\%) on RoboTwin 2.0 with and without motion pretraining under in-domain (ID) and out-of-domain (OOD) evaluation. $\Delta_{\mathrm{OOD}}$ denotes the gain from motion pretraining in percentage points under out-of-domain evaluation.}\vspace{-0.2cm}
\label{tab:robotwin_pertask}
\footnotesize
\setlength{\tabcolsep}{2pt}
\renewcommand{\arraystretch}{1.04}
\begin{tabular*}{\textwidth}{@{\extracolsep{\fill}}lrrrrr@{\hspace{12pt}}lrrrrr@{}}
\toprule
\multirow{2}{*}{Task}
 & \multicolumn{2}{c}{\makecell{w/o Motion\\Pretraining}}
& \multicolumn{2}{c}{\makecell{w/ Motion\\Pretraining}}
 & \multirow{2}{*}{\makecell{$\Delta_{\mathrm{OOD}}$\\(pp)}}
 & \multirow{2}{*}{Task}
 & \multicolumn{2}{c}{\makecell{w/o Motion\\Pretraining}}
& \multicolumn{2}{c}{\makecell{w/ Motion\\Pretraining}}
 & \multirow{2}{*}{\makecell{$\Delta_{\mathrm{OOD}}$\\(pp)}}\\
\cmidrule(lr){2-3}\cmidrule(lr){4-5}\cmidrule(lr){8-9}\cmidrule(lr){10-11}
 & ID & OOD & ID & OOD & & & ID & OOD & ID & OOD & \\
\midrule
\texttt{open\_microwave} & 99 & 60 & 100 & 82 & $+22$ & \texttt{dump\_bin\_bigbin} & 100 & 88 & 97 & 92 & $+4$ \\
\texttt{place\_shoe} & 91 & 55 & 94 & 74 & $+19$ & \texttt{place\_a2b\_left} & 88 & 46 & 88 & 50 & $+4$ \\
\texttt{beat\_block\_hammer} & 91 & 29 & 98 & 47 & $+18$ & \texttt{put\_bottles\_dustbin} & 86 & 70 & 88 & 74 & $+4$ \\
\texttt{press\_stapler} & 87 & 60 & 89 & 78 & $+18$ & \texttt{stack\_blocks\_three} & 79 & 37 & 77 & 41 & $+4$ \\
\texttt{lift\_pot} & 100 & 41 & 100 & 58 & $+17$ & \texttt{place\_bread\_basket} & 87 & 81 & 88 & 84 & $+3$ \\
\texttt{move\_stapler\_pad} & 48 & 17 & 44 & 34 & $+17$ & \texttt{place\_can\_basket} & 76 & 49 & 74 & 52 & $+3$ \\
\texttt{put\_object\_cabinet} & 74 & 19 & 82 & 35 & $+16$ & \texttt{place\_container\_plate} & 98 & 88 & 99 & 90 & $+2$ \\
\texttt{place\_empty\_cup} & 99 & 62 & 100 & 76 & $+14$ & \texttt{place\_object\_scale} & 88 & 73 & 95 & 75 & $+2$ \\
\texttt{place\_mouse\_pad} & 67 & 37 & 70 & 50 & $+13$ & \texttt{rotate\_qrcode} & 82 & 7 & 79 & 9 & $+2$ \\
\texttt{blocks\_ranking\_rgb} & 96 & 71 & 100 & 83 & $+12$ & \texttt{move\_can\_pot} & 86 & 29 & 87 & 30 & $+1$ \\
\texttt{pick\_dual\_bottles} & 99 & 67 & 98 & 79 & $+12$ & \texttt{shake\_bottle} & 100 & 99 & 100 & 100 & $+1$ \\
\texttt{place\_a2b\_right} & 86 & 41 & 90 & 52 & $+11$ & \texttt{shake\_bottle\_horizontally} & 100 & 99 & 100 & 100 & $+1$ \\
\texttt{turn\_switch} & 55 & 26 & 62 & 37 & $+11$ & \texttt{adjust\_bottle} & 98 & 89 & 100 & 89 & $0$ \\
\texttt{move\_pillbottle\_pad} & 99 & 37 & 100 & 47 & $+10$ & \texttt{grab\_roller} & 100 & 98 & 100 & 98 & $0$ \\
\texttt{place\_object\_stand} & 99 & 67 & 95 & 77 & $+10$ & \texttt{place\_bread\_skillet} & 91 & 78 & 93 & 78 & $0$ \\
\texttt{place\_phone\_stand} & 77 & 36 & 82 & 46 & $+10$ & \texttt{place\_burger\_fries} & 98 & 100 & 98 & 100 & $0$ \\
\texttt{stack\_blocks\_two} & 100 & 85 & 100 & 95 & $+10$ & \texttt{hanging\_mug} & 23 & 16 & 31 & 15 & $-1$ \\
\texttt{open\_laptop} & 98 & 59 & 98 & 68 & $+9$ & \texttt{place\_cans\_plasticbox} & 98 & 91 & 100 & 89 & $-2$ \\
\texttt{blocks\_ranking\_size} & 62 & 46 & 73 & 54 & $+8$ & \texttt{place\_fan} & 88 & 44 & 86 & 41 & $-3$ \\
\texttt{handover\_block} & 91 & 14 & 86 & 22 & $+8$ & \texttt{handover\_mic} & 100 & 22 & 99 & 17 & $-5$ \\
\texttt{place\_object\_basket} & 83 & 42 & 84 & 49 & $+7$ & \texttt{scan\_object} & 88 & 74 & 89 & 69 & $-5$ \\
\texttt{stamp\_seal} & 70 & 39 & 73 & 46 & $+7$ & \texttt{stack\_bowls\_three} & 83 & 70 & 77 & 65 & $-5$ \\
\texttt{place\_dual\_shoes} & 80 & 53 & 84 & 59 & $+6$ & \texttt{click\_bell} & 81 & 57 & 70 & 51 & $-6$ \\
\texttt{pick\_diverse\_bottles} & 86 & 61 & 86 & 66 & $+5$ & \texttt{move\_playingcard\_away} & 98 & 48 & 100 & 33 & $-15$ \\
\texttt{stack\_bowls\_two} & 96 & 75 & 93 & 80 & $+5$ & \texttt{click\_alarmclock} & 47 & 46 & 38 & 26 & $-20$ \\
\midrule
\multicolumn{7}{l}{\textbf{Overall (50 tasks)}} & \textbf{85.92} & \textbf{55.96} & \textbf{86.68} & \textbf{61.24} & $\mathbf{+5.28}$\\
\bottomrule
\end{tabular*}\vspace{-0.3cm}
\end{table*}

\subsection{Full-Data Training and Evaluation}
\label{app:robotwin:full-data}

Following prior work~\cite{Causal2026,FastWAM2026}, we additionally post-train a single policy on 50 clean and 500 randomized demonstrations per task, totaling 27,500 demonstrations across 50 tasks.
We use the configuration in Table~\ref{tab:robotwin_training}, with 90,000 updates and a peak learning rate of $5\times10^{-5}$.
Evaluation follows Section~\ref{app:robotwin:setup}, reporting Clean and Random success rates and their arithmetic mean.

As shown in Table~\ref{tab:robotwin_full_data}, \nickname{} achieves competitive performance under full-data training.
Compared with $\pi_{0.5}$, it improves average success from 79.75\% to 91.10\% and Random success from 76.76\% to 90.84\%.
These results show that our method retains its advantage when post-training includes more demonstrations and randomized scenes.

\begin{table}[!ht]
\centering
\footnotesize
\setlength{\tabcolsep}{3pt}
\caption{Success rates (\%) on RoboTwin 2.0 under full-data training. Avg. denotes the arithmetic mean of Clean and Random success rates.}\vspace{-0.2cm}
\label{tab:robotwin_full_data}
\begin{tabular*}{\linewidth}{@{\extracolsep{\fill}}lrrr@{}}
\toprule
Method & Clean & Random & Avg. \\
\midrule
\multicolumn{4}{l}{\textit{VLA baselines}} \\
$\pi_0$~\cite{P02025} & 65.92 & 58.40 & 62.16 \\
$\pi_{0.5}$~\cite{P052025} & 82.74 & 76.76 & 79.75 \\
X-VLA~\cite{XVLA2026} & 72.80 & 72.84 & 72.82 \\
ABot-M0~\cite{ABotM02026} & 86.06 & 85.08 & 85.57 \\
\midrule
\multicolumn{4}{l}{\textit{WAM baselines}} \\
LingBot-VA~\cite{Causal2026} & \textbf{92.93} & 91.55 & \textbf{92.24} \\
Fast-WAM~\cite{FastWAM2026} & 91.88 & \textbf{91.78} & 91.83 \\
4D-WAM~\cite{4DWAM2026} & 91.92 & 90.76 & 91.34 \\
\midrule
\textbf{\nickname{} (Ours)} & 91.36 & 90.84 & 91.10 \\
\bottomrule
\end{tabular*}
\par\vspace{3pt}
\parbox{\linewidth}{}\vspace{-0.3cm}
\end{table}

\section{Post-training\&Evaluation on LIBERO}
\label{app:libero}
This section describes the evaluation setup and post-training configuration for LIBERO. We report per-suite results for LIBERO and detailed results across perturbation categories in LIBERO-Plus and LIBERO-PRO.
\subsection{Benchmark and Evaluation Setup}
\label{app:libero:setup}

LIBERO~\cite{LIBERO2023} comprises four suites of ten tasks each: Spatial, Object, Goal, and Long.
Following OpenVLA~\cite{OpenVLA2025}, we pool 1,693 filtered demonstrations across the four suites to post-train a single policy.
The policy receives an external-camera image, a wrist-camera image, robot state, and a language instruction.
For in-domain evaluation, we use the default environment configuration and conduct 50 trials per task, totaling 2,000 trials.
For out-of-domain evaluation, we deploy the same policy on LIBERO-Plus~\cite{LIBEROPlus2026} and LIBERO-PRO\footnote{Xueyang Zhou et al. LIBERO-PRO: Towards Robust and Fair Evaluation of Vision-Language-Action Models Beyond Memorization. \emph{arXiv:2510.03827}, 2025.} without further tuning.
LIBERO-Plus includes 10,030 trials covering perturbations to camera viewpoint, robot initial state, language, lighting, background, image noise, and object layout.
LIBERO-PRO covers four perturbation categories, namely Object, Position, Semantic and Task. We conduct 50 trials per task and category, totaling 8,000 trials.

\subsection{Training Details}
\label{app:libero:training}
We follow the same model initialization procedure as in Section~\ref{app:robotwin:training}.
We use the frozen motion tokenizer to precompute motion targets from the external-camera view of each demonstration.
For actions, we use LIBERO's native seven-dimensional representation, comprising end-effector translation increments, axis-angle rotation increments, and a gripper command.
We apply per-dimension normalization to states and actions using the first and 99th percentiles.
We follow the same joint optimization procedure as RoboTwin 2.0, using the optimization settings in Table~\ref{tab:robotwin_training}.
At inference time, the policy predicts an action chunk of 10 steps and executes the entire chunk before replanning.

\subsection{Detailed Results}
\label{app:libero:results}

\subsubsection{In-domain Evaluation on LIBERO}
\label{app:libero:standard}

Table~\ref{tab:libero_suites} reports in-domain results across the four LIBERO suites.
Compared with $\pi_{0.5}$, \nickname{} improves average success from 96.9\% to 98.8\%.
The largest gain is on Long, where success increases from 92.4\% to 97.2\%.
These results suggest that motion priors help improve policy performance, particularly on long-horizon tasks.

\begin{table}[!t]
\centering
\caption{Per-suite in-domain success rates (\%) on LIBERO.}\vspace{-0.2cm}
\label{tab:libero_suites}
\footnotesize
\setlength{\tabcolsep}{2pt}
\begin{tabular*}{\linewidth}{@{\extracolsep{\fill}}lrrrrr@{}}
\toprule
Method & Spatial & Object & Goal & Long & Avg.\\
\midrule
\multicolumn{6}{l}{\textit{VLA baselines}}\\
$\pi_0$~\cite{P02025} & 98.0 & 96.8 & 94.4 & 88.4 & 94.4\\
$\pi_{0.5}$~\cite{P052025} & 98.8 & 98.2 & 98.0 & 92.4 & 96.9\\
X-VLA~\cite{XVLA2026} & 98.2 & 98.6 & 97.8 & 97.6 & 98.1\\
ABot-M0~\cite{ABotM02026} & 98.8 & 99.8 & 99.0 & 96.6 & 98.6\\
Track4Action~\cite{wang2026track4action} & 95.0 & 99.6 & 97.6 & 95.8 & 97.0\\
\midrule
\multicolumn{6}{l}{\textit{WAM baselines}}\\
Fast-WAM~\cite{FastWAM2026} & 98.2 & \textbf{100.0} & 97.0 & 95.2 & 97.6\\
LaMP~\cite{LaMP2026} & \textbf{99.4} & 99.8 & 97.4 & 96.7 & 98.3\\
Being-H0.7~\cite{luo2026beingh07} & -- & -- & -- & -- & \textbf{99.2}\\
World Pilot~\cite{lin2026worldpilot} & -- & -- & -- & -- & 98.5\\
ImageWAM~\cite{ImageWAM2026} & 97.2 & 99.2 & 98.8 & \textbf{98.4} & 98.4\\
4D-WAM~\cite{4DWAM2026} & 98.8 & 99.5 & 98.6 & 97.4 & 98.6\\
$\pi_{0.5}$ + JEPA Obj.~\cite{JEPAWAM2026} & 99.0 & 98.0 & 97.6 & 96.4 & 97.8\\
\midrule
\textbf{\nickname{} (Ours)} & 98.4 & \textbf{100.0} & \textbf{99.4} & 97.2 & 98.8\\
\bottomrule
\end{tabular*}
\end{table}

\subsubsection{Out-of-domain Evaluation on LIBERO-Plus}
\label{app:libero:plus}

Table~\ref{tab:libero_plus_categories} reports out-of-domain results across the seven LIBERO-Plus perturbation categories.
Compared with $\pi_{0.5}$, \nickname{} improves overall success from 84.4\% to 90.0\% without further tuning.
The largest gains occur under robot initial-state perturbations (88.19\%, +14.59 points) and camera perturbations (86.12\%, +7.72 points). These results suggest that motion priors help the policy generalize to changes in initial configurations and visual observations.

\begin{table*}[!t]
\centering
\caption{Out-of-domain success rates (\%) on LIBERO-Plus by perturbation category.}\vspace{-0.2cm}
\label{tab:libero_plus_categories}
\small
\setlength{\tabcolsep}{3pt}
\begin{tabular*}{\textwidth}{@{\extracolsep{\fill}}lrrrrrrrr@{}}
\toprule
Method & Camera & Robot & Language & Light & Background & Noise & Layout & Avg.\\
\midrule
\multicolumn{9}{l}{\textit{VLA baselines}}\\
$\pi_0$~\cite{P02025} & 13.8 & 6.0 & 58.8 & 85.0 & 81.4 & 79.0 & 68.9 & 53.6\\
$\pi_{0.5}$~\cite{P052025} & 78.4 & 73.6 & 80.8 & 96.2 & 94.1 & 89.0 & 84.5 & 84.4\\
X-VLA~\cite{XVLA2026} & 23.4 & \textbf{89.7} & 75.7 & 88.2 & 96.0 & 62.7 & 71.8 & 71.4\\
ABot-M0~\cite{ABotM02026} & 60.4 & 67.9 & 86.4 & 96.2 & 91.6 & 86.4 & 82.6 & 80.5\\
Track4Action~\cite{wang2026track4action} & 76.6 & 60.7 & 87.1 & 96.3 & 96.1 & 88.4 & 78.7 & 82.3\\
\midrule
\multicolumn{9}{l}{\textit{WAM baselines}}\\
Fast-WAM~\cite{FastWAM2026} & 16.4 & 44.5 & 68.9 & 78.2 & 53.7 & 37.7 & 60.7 & 51.5\\
LaMP~\cite{LaMP2026} & 64.5 & 69.6 & 88.2 & 95.3 & 97.4 & 76.9 & 73.8 & 79.3\\
Being-H0.7~\cite{luo2026beingh07} & -- & -- & -- & -- & -- & -- & -- & 82.1\\
World Pilot~\cite{lin2026worldpilot} & 82.8 & 60.6 & 87.2 & \textbf{98.6} & 96.4 & 93.6 & 80.5 & 84.7\\
ImageWAM~\cite{ImageWAM2026} & 80.8 & 50.3 & \textbf{91.4} & 98.1 & 85.5 & \textbf{93.8} & 80.5 & 83.1\\
4D-WAM~\cite{4DWAM2026} & 45.15 & 64.26 & 90.63 & 94.29 & 57.71 & 69.08 & 79.21 & 71.0\\
$\pi_{0.5}$ + JEPA Obj.~\cite{JEPAWAM2026} & 66.0 & 82.0 & 86.5 & 96.8 & 96.0 & 88.3 & \textbf{88.3} & 86.3\\
\midrule
\textbf{\nickname{} (Ours)} & \textbf{86.12} & 88.19 & 85.17 & 97.81 & \textbf{98.98} & 91.88 & 86.23 & \textbf{90.0}\\

\bottomrule
\end{tabular*}
\end{table*}

\subsubsection{Out-of-domain Evaluation on LIBERO-PRO}
\label{app:libero:pro}

Table~\ref{tab:libero_pro} reports out-of-domain results across the four LIBERO-PRO perturbation categories.
Compared with $\pi_{0.5}$, \nickname{} improves average success from 53.31\% to 60.05\%.
The largest gains occur under Task perturbations (26.25\%, +25.50 points) and Position perturbations (30.70\%, +9.95 points).
These results suggest that motion priors help the policy generalize to new task requirements and object placements.

\begin{table}[!t]
\centering
\caption{Out-of-domain success rates (\%) on LIBERO-PRO by perturbation category.}\vspace{-0.2cm}
\label{tab:libero_pro}
\footnotesize
\setlength{\tabcolsep}{2pt}
\begin{tabular*}{\linewidth}{@{\extracolsep{\fill}}lrrrrr@{}}
\toprule
Method & Object & Position & Semantic & Task & Avg.\\
\midrule
$\pi_0$~\cite{P02025} & 90.50 & 0.00 & 90.50 & 0.00 & 45.25\\
$\pi_{0.5}$~\cite{P052025} & \textbf{96.00} & 20.75 & 95.75 & 0.75 & 53.31\\
X-VLA~\cite{XVLA2026} & 79.00 & 0.75 & 96.75 & 6.75 & 45.81\\
\midrule
\textbf{\nickname{} (Ours)} & 85.75 & \textbf{30.70} & \textbf{97.50} & \textbf{26.25} & \textbf{60.05}\\
\bottomrule
\end{tabular*}
\end{table}

\section{Post-training\&Evaluation on RoboCasa24}
\label{app:robocasa}
This section describes the evaluation setup and post-training configuration for RoboCasa24. We provide detailed per-task results and overall success rates.
\subsection{Benchmark and Evaluation Setup}
\label{app:robocasa:setup}
RoboCasa24~\cite{RoboCasa2024} contains 24 kitchen manipulation tasks involving articulated objects, appliances, and object rearrangement.
Following Cosmos Policy~\cite{Cosmos2026}, we pool 50 demonstrations per task to post-train a single policy on 1,200 demonstrations.
The policy receives two external-camera images, a wrist-camera image, robot state, and a language instruction.
We evaluate the policy over 50 trials per task for each of three random seeds, totaling 150 trials per task and 3,600 trials overall.
We aggregate successful trials across seeds to compute per-task and overall success rates.

\subsection{Training Details}
\label{app:robocasa:training}

We follow the same model initialization procedure as in Section~\ref{app:robotwin:training}.
We use the frozen motion tokenizer to precompute motion targets from both external-camera views of each demonstration.
We concatenate the motion tokens from both views, using learned slot and view embeddings to distinguish them while sharing temporal RoPE positions across corresponding time steps.
For actions, we use a seven-dimensional representation comprising end-effector translation increments, rotation increments, and a gripper command.
We apply per-dimension normalization to states and actions using the first and 99th percentiles.
We follow the same joint optimization procedure as RoboTwin 2.0, using the optimization settings in Table~\ref{tab:robotwin_training}.
At inference time, the policy predicts an action chunk of 50 steps and executes the first 20 steps before replanning.

\subsection{Detailed Results}
\label{app:robocasa:results}

Table~\ref{tab:robocasa_pertask} reports per-task success rates on RoboCasa24.
\nickname{} achieves 70.72\% overall success and outperforms our reproduced $\mu_0$ baseline on 23 of the 24 tasks.
These results further demonstrate the effectiveness of our method across diverse kitchen manipulation tasks, including articulated-object manipulation, object transport, and appliance interaction.

\begin{table}[!t]
\centering
\caption{Per-task success rates (\%) on RoboCasa24. Results for $\mu_0$ are from our reproduction.}\vspace{-0.2cm}
\label{tab:robocasa_pertask}
\footnotesize
\setlength{\tabcolsep}{1.5pt}
\renewcommand{\arraystretch}{1.03}
\begin{tabular*}{\columnwidth}{@{\extracolsep{\fill}}lrr@{\hspace{7pt}}lrr@{}}
\toprule
Task & $\mu_0$ & {\fontsize{7.5}{8.5}\selectfont\makecell{\textbf{\nickname{}}\\\textbf{(Ours)}}} & Task & $\mu_0$ & {\fontsize{7.5}{8.5}\selectfont\makecell{\textbf{\nickname{}}\\\textbf{(Ours)}}}\\
\midrule
Close double door & 65.33 & \textbf{93.33} & Counter$\to$sink & 14.00 & \textbf{72.67}\\
Close drawer & 98.67 & \textbf{99.33} & Counter$\to$stove & 14.67 & \textbf{78.00}\\
Close single door & 60.00 & \textbf{98.67} & Micro.$\to$counter & 8.67 & \textbf{31.33}\\
Coffee: button & 70.67 & \textbf{75.33} & Sink$\to$counter & 20.67 & \textbf{68.67}\\
Coffee: serve mug & \textbf{59.33} & 56.67 & Stove$\to$counter & 10.67 & \textbf{74.00}\\
Coffee: setup mug & 16.00 & \textbf{22.67} & Microwave off & 34.67 & \textbf{100.00}\\
Open double door & 39.33 & \textbf{92.67} & Faucet off & 52.00 & \textbf{94.67}\\
Open drawer & 53.33 & \textbf{78.67} & Stove off & 12.67 & \textbf{14.67}\\
Open single door & 14.00 & \textbf{95.33} & Microwave on & 75.33 & \textbf{94.00}\\
Cab.$\to$counter & 6.00 & \textbf{39.33} & Faucet on & 46.00 & \textbf{72.67}\\
Counter$\to$cab. & 6.67 & \textbf{67.33} & Stove on & 30.67 & \textbf{55.33}\\
Counter$\to$micro. & 2.67 & \textbf{44.67} & Turn sink spout & 55.33 & \textbf{77.33}\\
\midrule
\multicolumn{4}{l}{\textbf{Overall (24 tasks)}} & 36.14 & \textbf{70.72}\\
\bottomrule
\end{tabular*}
\end{table}

\section{Post-training\&Evaluation on Real Tasks}
\label{app:real}

This section describes the real-world tasks, evaluation setup, and post-training configuration. We present qualitative rollout comparisons with baselines on two tasks.

\subsection{Task and Evaluation Setup}
\label{app:real:setup}

We use an Astribot S1 robot with two 7-DoF arms for four manipulation tasks, illustrated in Figure~\ref{fig:real_world}:
\begin{itemize}[leftmargin=*, noitemsep, topsep=2pt]
    \item \textbf{Pick and Place:} Grasping a specified object from a cluttered scene and placing it onto a target plate. We evaluate the task with six different target objects: a lemon, an eggplant, a red strawberry, an egg, a pumpkin, and an apple.

    \item \textbf{Stack Cups:} Stacking three colored cups in a specified color order. We evaluate all six possible stacking orders of the red, blue, and green cups.

    \item \textbf{Make a Bouquet:} Selecting specified crocheted flowers out of five categories and arranging them in a vase. We evaluate four flower combinations: an orange tulip and a red heart; a yellow carnation and a yellow sunflower; a red rose and a yellow carnation; and an orange tulip, a red rose, and a yellow sunflower.

    \item \textbf{Hammer Pegs:} Using a hammer to strike upright wooden pegs flush into the base. We evaluate four different arrangements of three upright pegs.
\end{itemize}
We collect 400 demonstrations per task and post-train a separate policy for each task.
Each policy receives a head-camera image, two wrist-camera images, robot state, and a language instruction.
We conduct 24 evaluation trials per task, totaling 96 trials across the 20 task variations.
\subsection{Training Details}
\label{app:real:training}

For each task, we initialize the motion expert from the pretrained checkpoint described in Section~\ref{app:pretrain}, and initialize the VLM and action expert from $\pi_{0.5}$~\cite{P052025}.
We use the frozen motion tokenizer to precompute motion targets from the head-camera view of each demonstration.
For actions, we use a 29-dimensional representation comprising torso and end-effector poses (3D translation and 6D rotation each) and two absolute gripper commands.
Pose targets are relative to each chunk's initial poses, with translations in local coordinates.
States and actions are normalized per dimension using the first and 99th percentiles of each task's training data.
We jointly optimize the VLM, motion expert, and action expert using Equation~\eqref{eq:posttrain_loss}, with $\lambda=0.1$ and the optimization settings in Table~\ref{tab:real_training}.
At inference time, the policy predicts an action chunk of 50 steps and executes the first 20 steps before replanning.
\begin{table}[!ht]
\centering
\small
\setlength{\tabcolsep}{3pt}
\caption{Post-training configuration for four real-world tasks.}\vspace{-0.2cm}
\label{tab:real_training}
\begin{tabular}{@{}p{0.55\linewidth}p{0.41\linewidth}@{}}
\toprule
Setting & Value \\
\midrule
Image resolution & $224\times224$ \\
Image augmentation & Color jitter \\
Motion loss weight $\lambda$ & $0.1$ \\
\midrule
Optimizer & AdamW \\
Adam coefficients $(\beta_1,\beta_2)$ & $(0.9,0.95)$ \\
Global batch size & 256 \\
Training epochs & 10 \\
Peak / final learning rate & $5\!\times\!10^{-5}$ / $3\!\times\!10^{-6}$ \\
Learning-rate schedule & Cosine decay \\
Learning-rate warmup updates & 100 \\
Weight decay & $10^{-10}$ \\
Gradient clipping norm & $1.0$ \\
EMA decay & $0.99$ \\
Mixed precision & BF16 \\
\bottomrule
\end{tabular}\vspace{-0.3cm}
\end{table}

\subsection{Detailed Results}
\label{app:real:results}

\begin{figure*}[t]
\centering
\includegraphics[width=\textwidth]{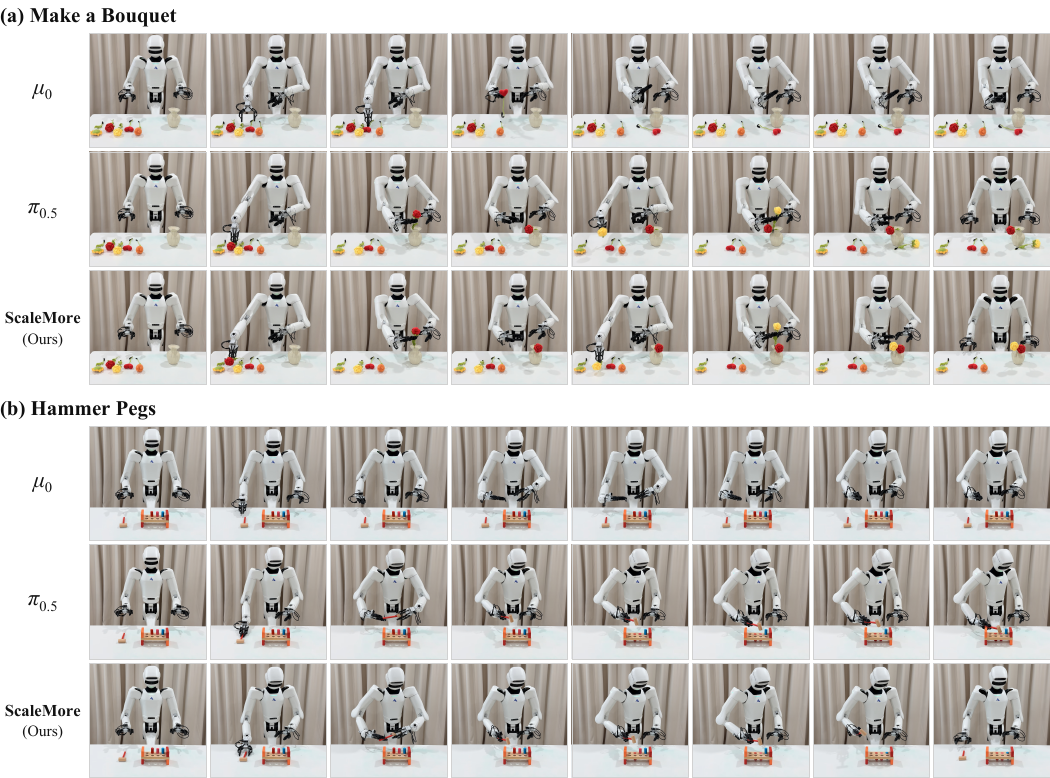}
\caption{Qualitative rollout comparisons of \nickname{}, $\pi_{0.5}$, and $\mu_0$ on Make a Bouquet and Hammer Pegs. Each row shows eight selected frames from one rollout.}\vspace{-0.2cm}
\label{fig:real_world_rollouts}
\end{figure*}

As shown in Table~\ref{tab:real-robot}, \nickname{} achieves the highest average success rate, with the largest margin over $\pi_{0.5}$ on Hammer Pegs.
Figure~\ref{fig:real_world_rollouts} provides qualitative comparisons on Make a Bouquet and Hammer Pegs.
On Make a Bouquet, \nickname{} places both flowers in the vase, while both baselines drop one flower.
On Hammer Pegs, \nickname{} drives down all 3 pegs and returns the hammer, whereas $\pi_{0.5}$ leaves one peg protruding and $\mu_0$ fails to pick up the hammer.

\section{Additional Analyses}
\label{app:analyse}

We first describe the model configurations and compute accounting used in the scaling experiments. We then evaluate trajectory prediction accuracy across motion expert sizes and methods. Lastly, we report the inference latency of joint motion-action generation.

\subsection{Details of Scaling Analysis}
\label{app:analyse:scaling}

We control the model size of the motion expert through its hidden width $d$ and feed-forward intermediate dimension $d_{\mathrm{ff}}$, as summarized in Table~\ref{tab:motion_scaling_sizes}.
The 0.4B to 5.8B configurations use $d_{\mathrm{ff}}=4d$; the 0.2B configuration instead retains a hidden width of 1024 and reduces the feed-forward dimension to 1024.
The tokenizer, conditioning VLM, and all other architectural settings remain fixed.
All configurations are trained on the same pretraining corpus with the same motion-token supervision, keeping the tokenizer and VLM frozen.
Parameter counts and cumulative dense training FLOPs are reported for the motion expert alone, excluding the tokenizer and VLM.

Figures~\ref{fig:scaling}\&\ref{fig:model_scale} illustrate how motion pretraining loss scales with training compute and model size.
In Figure~\ref{fig:scaling}, each curve corresponds to a distinct model size, and the minimum training loss achieved at each size follows a clear linear downward trend along the dashed line.
Notably, this linear trend extends without saturation through the largest tested scale, indicating that further increasing model size yields stronger pretraining models.
In Figure~\ref{fig:model_scale}, each curve represents a fixed compute budget across model capacities.
For every compute budget, an optimal model size achieves the lowest training loss, and the minimum-loss points across budgets likewise align along a straight downward line.

\begin{table}[t]
\centering
\small
\setlength{\tabcolsep}{3pt}
\caption{Motion expert configurations for the scaling analysis.}
\label{tab:motion_scaling_sizes}\vspace{-0.2cm}
\begin{tabular*}{\linewidth}{@{\extracolsep{\fill}}lrrr@{}}
\toprule
Model & Parameters (M) & $d$ & $d_{\mathrm{ff}}$ \\
\midrule
0.2B & 262.3 & 1024 & 1024 \\
0.4B & 432.1 & 1024 & 4096 \\
0.9B & 906.9 & 1536 & 6144 \\
2.8B & 2848.6 & 2816 & 11264 \\
5.8B & 5868.3 & 4096 & 16384 \\
\bottomrule
\end{tabular*}\vspace{-0.3cm}
\end{table}

\subsection{Motion Prediction Quality}
\label{app:analyse:motion_quality}
We evaluate 3D object trajectory prediction performance across varying model capacities of the motion expert, followed by quantitative and qualitative comparisons against existing methods.
Prediction accuracy is reported in meters using average displacement error (ADE) over the full horizon and final displacement error (FDE) at the terminal step.
Specifically, ADE averages the Euclidean distance between predicted and reference 3D positions over all evaluated object points and prediction steps.
FDE averages the same distance over the evaluated object points at the final prediction step.
Both metrics are reported in meters.
Conditioned on the initial image and language instruction, our motion expert generates future motion tokens, which the auxiliary decoder $\boldsymbol{\mathcal{D}}$ maps to 3D object trajectories for evaluation.

\textbf{Effect of Model Size}:
Complementing the pretraining-loss scaling analysis, we evaluate all five model configurations from Table~\ref{tab:motion_scaling_sizes} on the out-of-domain setting of RoboTwin 2.0 after 50,000 training updates, keeping the tokenizer, decoder, and inference settings fixed.

As shown in Table~\ref{tab:motion_capacity_ade}, scaling the motion expert from 0.4B to 2.8B reduces ADE and FDE by 15.2\% and 21.9\%, respectively, whereas further enlarging the model to 5.8B increases errors to 0.0755\,m in ADE and 0.1277\,m in FDE.
Achieving the lowest ADE and FDE across all tested scales under this training setting, the 2.8B expert is adopted as our default configuration.

\textbf{Comparisons with Existing Methods}:
We compare our default 2.8B motion expert against MolmoMotion~\cite{zhang2026molmomotion}, $\mu_0$~\cite{M02026}, and constant-velocity extrapolation on the test splits of EgoDex and the out-of-domain setting of RoboTwin 2.0.
Because EgoDex is included in the pretraining corpora of all three learned models, we directly evaluate their pretrained checkpoints on its test split without additional fine-tuning.
Conversely, since neither baseline is trained on RoboTwin 2.0, we additionally fine-tune both on demonstrations across all 50 tasks under
the standard clean configuration and evaluate both their pretrained and fine-tuned checkpoints.

\begin{table}[t]
\centering
\small
\setlength{\tabcolsep}{3pt}
\caption{Effect of model size on 3D object trajectory prediction errors (m) on RoboTwin 2.0 out-of-domain test set.}\vspace{-0.2cm}
\label{tab:motion_capacity_ade}
\begin{tabular*}{\linewidth}{@{\extracolsep{\fill}}lrr@{}}
\toprule
Model & ADE $\downarrow$ & FDE $\downarrow$ \\
\midrule
0.2B & 0.0885 & 0.1480 \\
0.4B & 0.0879 & 0.1477 \\
0.9B & 0.0829 & 0.1321\\
2.8B & \textbf{0.0745} &  \textbf{0.1153}\\
5.8B & 0.0755 & 0.1277\\
\bottomrule
\end{tabular*}\vspace{-0.3cm}
\end{table}

\begin{table}[t]
\centering
\small
\setlength{\tabcolsep}{4pt}
\caption{Comparison of 3D object trajectory prediction errors (m) on EgoDex and RoboTwin 2.0.}\vspace{-0.2cm}
\label{tab:motion_prediction_quality}
\begin{tabular*}{\linewidth}{@{\extracolsep{\fill}}lrr@{}}
\toprule
Method & ADE $\downarrow$ & FDE $\downarrow$ \\
\midrule
\multicolumn{3}{c}{\textit{EgoDex (test)}} \\
\midrule
Constant-velocity extrapolation & 0.1442 & 0.2495 \\
MolmoMotion (pretrained) & 0.1119 & 0.1557 \\
$\mu_0$ (pretrained) & 0.1146 & 0.1599 \\
\textbf{\nickname{} (2.8B)} & \textbf{0.0883} & \textbf{0.1164} \\
\midrule
\multicolumn{3}{c}{\textit{RoboTwin 2.0 (OOD)}} \\
\midrule
Constant-velocity extrapolation & 0.1186 & 0.2330 \\
MolmoMotion (pretrained) & 0.1316 & 0.2419 \\
MolmoMotion (finetuned) & 0.0931 & 0.1555 \\
$\mu_0$ (pretrained) & 0.1266 & 0.1824 \\
$\mu_0$ (finetuned) & 0.0932 & 0.1643 \\
\textbf{\nickname{} (2.8B)} & \textbf{0.0745} & \textbf{0.1153} \\
\bottomrule
\end{tabular*}
\end{table}

\begin{figure*}[p]
\centering
\includegraphics[width=\textwidth,height=0.87\textheight,keepaspectratio]{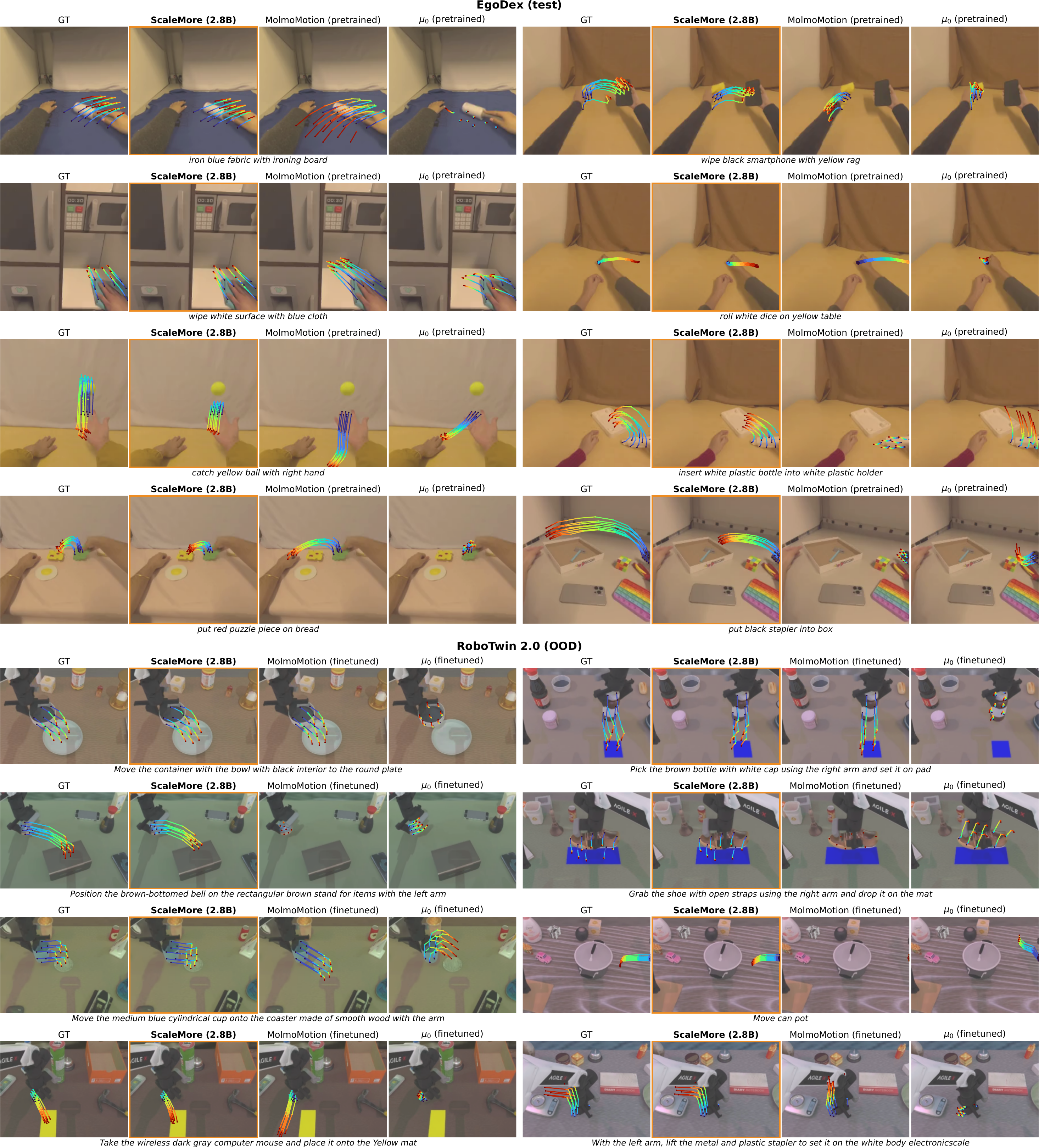}
\caption{Qualitative motion predictions on the test splits of EgoDex (top) and RoboTwin 2.0 out-of-domain setting (bottom). Each example shows, from left to right, ground-truth trajectories and predictions from \nickname{}, MolmoMotion, and $\mu_0$, projected onto the same initial observation. Colors indicate temporal progression along each trajectory.}
\label{fig:motion_prediction_gallery}
\end{figure*}

As shown in Table~\ref{tab:motion_prediction_quality}, our model achieves the lowest ADE and FDE on both datasets.
On EgoDex, our method reduces ADE and FDE by 21.1\% and 25.2\%.
On the out-of-domain setting of RoboTwin 2.0, our method reduces ADE and FDE by 20.0\% and 25.9\%, showing lower prediction errors even after the baseline is adapted to the target dataset.
Figure~\ref{fig:motion_prediction_gallery} provides qualitative comparisons on both datasets.
For each example, we project the predicted and ground-truth 3D trajectories onto the same initial observation, enabling comparisons of their spatial paths and final object positions.

\subsection{Inference Efficiency}
\label{app:analyse:efficiency}
We measure the inference latency on a single NVIDIA A800 with batch size 1, 3 camera images, 10 denoising steps, and a 50-step action horizon.
Latency includes input/output processing, VLM encoding, and action sampling; for \nickname{}, motion and actions are jointly denoised.
Table~\ref{tab:inference_efficiency} reports the mean latency over 100 runs after warmup.
The 2.8B configuration generates a 50-step action chunk in 210.8\,ms on average, compared with 86.7\,ms for $\pi_{0.5}$.
\begin{table}[!ht]
\centering
\caption{Mean inference latency per 50-step action chunk.}\vspace{-0.2cm}
\label{tab:inference_efficiency}
\begin{tabular*}{\linewidth}{@{\extracolsep{\fill}}lr@{}}
\toprule
Model & Mean latency (ms) \\
\midrule
$\pi_{0.5}$ & 86.7 \\
$\pi_{0.5}$ + 0.4B motion expert & 112.7 \\
$\pi_{0.5}$ + 0.9B motion expert & 127.7 \\
$\pi_{0.5}$ + 2.8B motion expert & 210.8 \\
\bottomrule
\end{tabular*}\vspace{-0.2cm}
\end{table}

\section{More Ablation Studies}
\label{app:abl}

We conduct additional ablation studies on RoboTwin 2.0 to analyze the effectiveness of each component in \nickname{}, reporting out-of-domain success rates in Table~\ref{tab:additional_ablation}.
We follow the post-training and evaluation settings in Section~\ref{app:robotwin} and repeat selected results from Table~\ref{tab:abl} for comparison.

\textbf{(1) and (2) Replacing Latent Motion with Explicit Coordinates}:
To assess the contribution of latent motion representations, we bypass the motion tokenizer and train the motion expert to predict explicit 3D trajectories directly, without and with motion pretraining.
We keep the expert hidden width, Transformer blocks, and post-training settings unchanged; the pretrained explicit and latent variants use the same pretraining data and number of updates.

\textbf{(3) Without Motion Pretraining}:
To evaluate the effectiveness of motion pretraining, we randomly initialize the motion expert and post-train it on RoboTwin 2.0.

\textbf{(4) Expanding the Action Expert}:
To assess the contribution of model capacity, we expand the $\pi_{0.5}$ action expert to closely match the combined parameter count of our action and motion experts: 3.275B versus 3.279B, excluding the VLM.
We initialize the expanded expert from pretrained $\pi_{0.5}$ weights and keep the VLM architecture unchanged.

\textbf{(5) to (7) Varying the Motion Loss Weight}:
To examine the effect of the motion-loss weight, we vary $\lambda$ in Equation~\eqref{eq:posttrain_loss} using the pretrained 2.8B motion expert, keeping all others unchanged.
We evaluate $\lambda\in\{0.05,0.5,1.0\}$ against the default $\lambda=0.1$ used by the full model.

\textbf{Analysis}:
Table~\ref{tab:additional_ablation} shows that motion pretraining improves success by 5.28 percentage points with latent motion, compared with 1.20 percentage points with explicit coordinates, suggesting that the latent representation better supports learning transferable motion priors.
At a similar parameter count, the expanded action expert achieves 49.56\% success, below 55.96\% for our model without motion pretraining and 61.24\% with pretraining.
These results support the benefits of joint motion-action modeling and pretrained motion priors beyond increased model capacity.
For the motion-loss weight, the default $\lambda=0.1$ achieves the highest success rate of 61.24\% among the tested values, while $\lambda=0.05$ remains close at 60.74\%.
Larger weights reduce success to around 58.8\%, supporting the use of a modest motion-loss weight during post-training.

\begin{table}[t]
\centering
\caption{Additional ablation results on RoboTwin 2.0, reported as success rates (\%) on out-of-domain evaluation tasks.}
\label{tab:additional_ablation}
\vspace{-0.2cm}
\small
\setlength{\tabcolsep}{8pt}
\renewcommand{\arraystretch}{1.10}

\begin{tabular}{lc}
\toprule
 & SR \\
\midrule

\multicolumn{2}{l}{\textbf{Model Designs:}} \\
(1) Explicit coordinates w/o pretraining & 54.04 \\
(2) Explicit coordinates w/ pretraining & 55.24 \\
(3) Without motion pretraining & 55.96 \\
(4) Expanding the action expert & 49.56 \\
\midrule

\multicolumn{2}{l}{\textbf{Motion Loss Weight:}} \\
(5) $\lambda=0.05$ & 60.74 \\
(6) $\lambda=0.5$ & 58.80 \\
(7) $\lambda=1.0$ & 58.88 \\

\midrule
\textbf{Full model ($\lambda=0.1$)} & \textbf{61.24} \\

\bottomrule
\end{tabular} \vspace{-0.3cm}
\end{table}

\end{document}